\documentclass[10pt]{fairmeta}

\usepackage{wrapfig}
\usepackage{tabularx}
\usepackage{longtable}
\usepackage{textcomp}
\usepackage{stfloats}
\usepackage{url}
\usepackage{verbatim}
\usepackage{adjustbox}
\usepackage{multirow}
\usepackage{pifont}
\usepackage{amsmath,amssymb,amsfonts}
\usepackage{mathtools}
\usepackage{amsthm}
\usepackage{colortbl}
\usepackage{enumitem}
\usepackage{makecell}
\usepackage{caption}
\usepackage{fontawesome}
\usepackage{titletoc}

\microtypesetup{expansion=false}
\hypersetup{
  pdftitle={Physics First Exam: Can Frontier Agents Complete Foundational Physics Experiments?},
  pdfauthor={Zhengzhou Cai, Yuxin Chen, Jiazhou Xu, Shugui Liu, Rui Wang, Xierui Song, Xiangnan He, Xiang Wang, An Zhang, Tat-Seng Chua},
  pdfsubject={Physically grounded and unprivileged benchmark for experimental physics}
}

\providecommand{\eg}{\emph{e.g., }}

\newcommand{\modelicon}[2]{%
  \raisebox{-0.22\height}{\includegraphics[height=1.05em]{figures/model_icon/#1}}\,#2}

\definecolor{cmarkcolor}{HTML}{1B6E5B}
\definecolor{pmarkcolor}{HTML}{B45309}
\definecolor{xmarkcolor}{HTML}{9CA3AF}
\newcommand{\cmark}{\textcolor{cmarkcolor}{\ding{51}}}
\newcommand{\pmark}{\textcolor{pmarkcolor}{$\circ$}}
\newcommand{\xmark}{\textcolor{xmarkcolor}{\ding{55}}}

\newtcolorbox{researchquestion}{enhanced,
  width=0.94\linewidth, center,
  colback=metabg!8, colframe=metabg!8, boxrule=0pt, arc=5pt,
  left=10pt, right=10pt, top=8pt, bottom=8pt,
  before skip=9pt, after skip=10pt, fontupper=\normalsize}

\newcolumntype{L}[1]{>{\raggedright\arraybackslash}p{#1}}
\newcolumntype{C}[1]{>{\centering\arraybackslash}p{#1}}
\newcolumntype{R}[1]{>{\raggedleft\arraybackslash}p{#1}}

\definecolor{pfenavy}{HTML}{143973}
\definecolor{pfeborder}{HTML}{CBD5E1}
\definecolor{pfebg}{HTML}{F8FAFC}

\newtcolorbox{promptbox}[1]{
  enhanced, breakable,
  colback=pfebg, colframe=pfenavy!55,
  colbacktitle=pfenavy!12, coltitle=pfenavy,
  fonttitle=\small\sffamily\bfseries,
  title={#1},
  boxrule=0.65pt, arc=4pt,
  left=8pt, right=8pt, top=6pt, bottom=6pt,
  toptitle=4pt, bottomtitle=4pt,
  before skip=8pt, after skip=8pt,
  fontupper=\footnotesize\ttfamily
}

\newtcolorbox{casecard}[1]{
  enhanced,
  colback=pfebg, colframe=pfenavy!45,
  colbacktitle=pfenavy, coltitle=white,
  fonttitle=\small\sffamily\bfseries,
  title={#1},
  boxrule=0.65pt, arc=4pt,
  left=8pt, right=8pt, top=5pt, bottom=5pt,
  toptitle=4pt, bottomtitle=4pt,
  before skip=6pt, after skip=6pt,
  fontupper=\small
}

\fancypagestyle{firstheader}{%
  \fancyhf{}%
  \fancyfoot[C]{\thepage}%
  \renewcommand{\headrulewidth}{0pt}%
}

\titlecontents{section}[1.8em]
  {\addvspace{13pt}\normalsize\sffamily\bfseries\color{pfenavy}}
  {\contentslabel{1.8em}}
  {\hspace*{-1.8em}}
  {\titlerule*[0.6pc]{.}\contentspage}
\titlecontents{subsection}[3.9em]
  {\addvspace{6pt}\small\sffamily\color{black!80}}
  {\contentslabel{2.3em}}
  {\hspace*{-2.3em}}
  {\titlerule*[0.6pc]{.}\contentspage}

\newcommand{\contributorslist}{}

\newcommand{\coreauthorlabel}{}

\newcommand{\institutionlogos}{%
  \raisebox{-0.5\height}{\includegraphics[height=0.85cm]{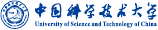}}%
  \hspace{0.28cm}%
  \raisebox{-0.5\height}{\includegraphics[height=0.85cm]{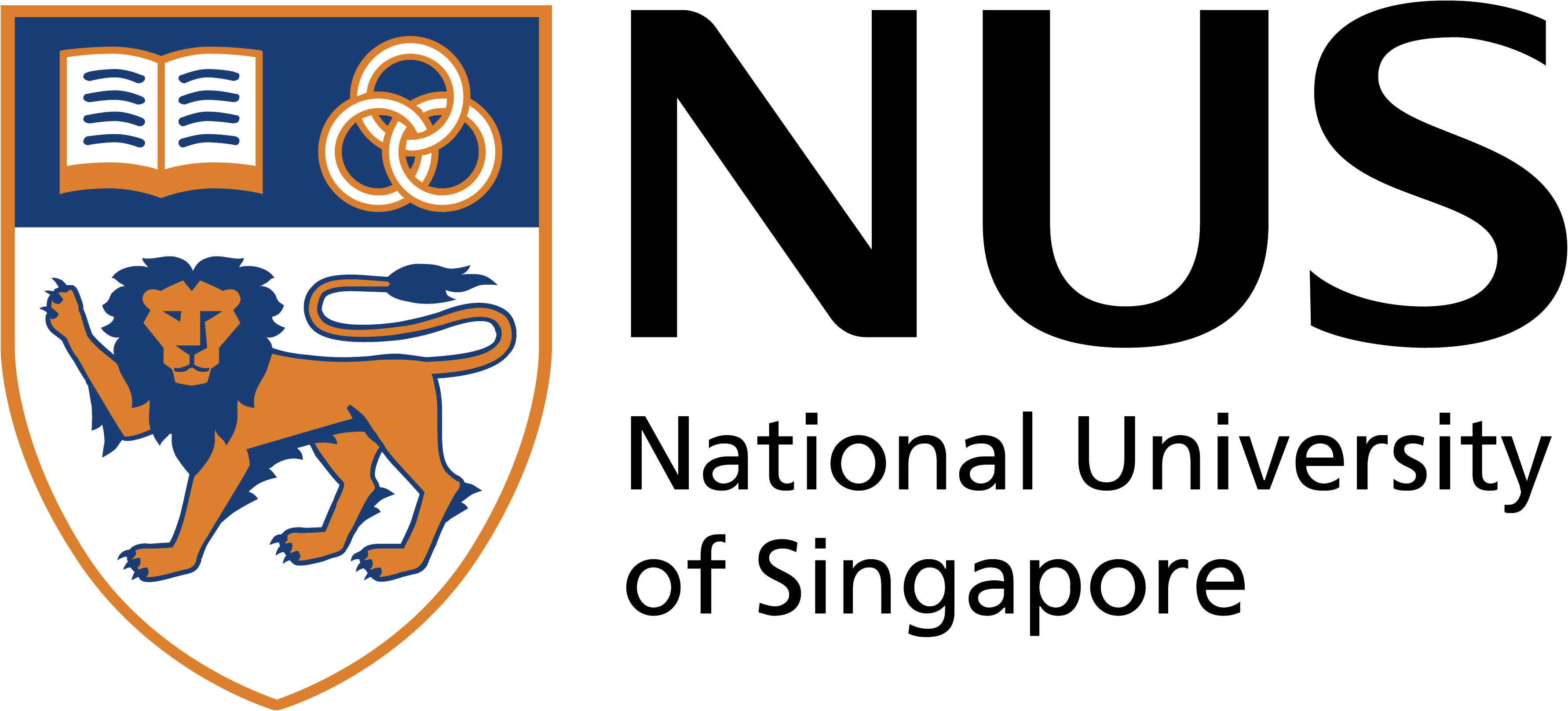}}%
  \hspace{0.28cm}%
  \raisebox{-0.5\height}{\includegraphics[height=0.52cm]{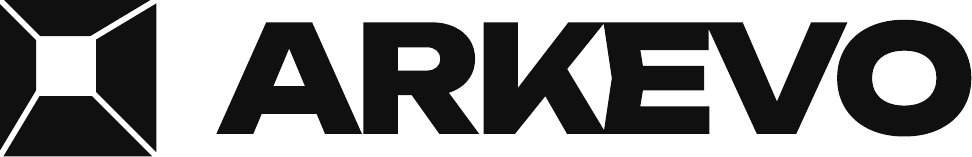}}%
}
\newcommand{\projectlinks}{%
  {\small\sffamily\begin{tabular}{@{}l@{}}
    \textbf{\faGithub\ GitHub:} \href{https://github.com/conctsai/pfe-bench}{https://github.com/conctsai/pfe-bench} \\[2pt]
    \textbf{\raisebox{-0.18\height}{\includegraphics[height=1.05em]{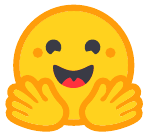}}\ Hugging Face:} \href{https://huggingface.co/datasets/conctsai/pfe-bench}{https://huggingface.co/datasets/conctsai/pfe-bench} \\[2pt]
    \textbf{\faGlobe\ Project:} \href{https://pfe-bench.github.io/}{https://pfe-bench.github.io/}
  \end{tabular}}%
}
\newcommand{\titlefooter}{\projectlinks\\[8pt]\mbox{}\hfill\institutionlogos}

\title{{\fontsize{20pt}{24pt}\selectfont Physics First Exam:} \\ Can Frontier Agents Complete Foundational Physics Experiments?}

\renewcommand{\authorformat}[2][]{\mbox{\sffamily\bfseries #2$^{#1}$}}
\author[1,*]{Zhengzhou Cai}
\author[2,3,*,\dagger]{Yuxin Chen}
\author[1]{Jiazhou Xu}
\author[1]{Shugui Liu}
\author[1]{Rui Wang}
\author[3]{Xierui Song}
\author[1]{Xiangnan He}
\author[1]{Xiang Wang}
\author[1,\dagger]{An Zhang}
\author[2]{Tat-Seng Chua}

\renewcommand{\affiliationformat}[2][]{{\small $^{#1}$#2}}
\affiliation[1]{University of Science and Technology of China\quad}
\affiliation[2]{National University of Singapore\quad}
\affiliation[3]{ArkEvo Lab}

\renewcommand{\contributionformat}[2][]{{\footnotesize $^{#1}$#2}}
\renewcommand{\contribution}[2][]{\addtolist[#1]{#2}{\contributionlist}{\contributionformat}{\quad}}
\contribution[*]{Equal contribution}
\contribution[\dagger]{Corresponding authors}

\abstract{%
Physics advances through two complementary pillars: theory and experiment.
Existing efforts to evaluate large language model (LLM) agents for physical law discovery largely focus on the theoretical pillar, where agents solve textbook problems or infer governing equations from pre-collected data.
Those that involve experiments typically rely on idealized simulators accessed through programmatic interfaces, leaving unexamined whether frontier agents can conduct a physics experiment under real-world constraints.
To fill this gap, we introduce \textbf{Physics First Exam} (\textbf{PFE}), a benchmark of 110 foundational experiments from five disciplines, each reconstructed as an interactive 3D laboratory driven by code.
PFE reconstructs each laboratory with visual, physical, and interaction fidelity: the laboratory reproduces the appearance of real apparatus, evolves under its governing laws with realistic measurement errors, and is operated solely through a unified visual interface without privileged access.
Given only an experimental goal, agents must therefore carry out the entire experimental procedure themselves, from designing the experiment to obtaining a reliable measurement.
In selected laboratories we further alter known physical constants, so that target quantities must be measured and cannot be recalled from textbook knowledge.
Across nine frontier model--harness pairs, even the strongest configuration, GPT-6-Astra with Codex, completes only 50\% of the experiments, while all open-weight models remain below 12\%. 
Failure attribution further shows that weaker models fail mainly at visual perception and embodied control, whereas stronger ones fail at experimental practice, most often by leaving measurement errors uncorrected. 
These results indicate that reliable experimentation under real-world constraints, a prerequisite for discovering physical laws, remains beyond current agents.%
}

\begin{document}
\thispagestyle{firstheader}
\maketitle
\pagestyle{plain}

\section{Introduction}
\label{sec:intro}

\begin{figure*}[t]
  \centering
  \includegraphics[width=\textwidth]{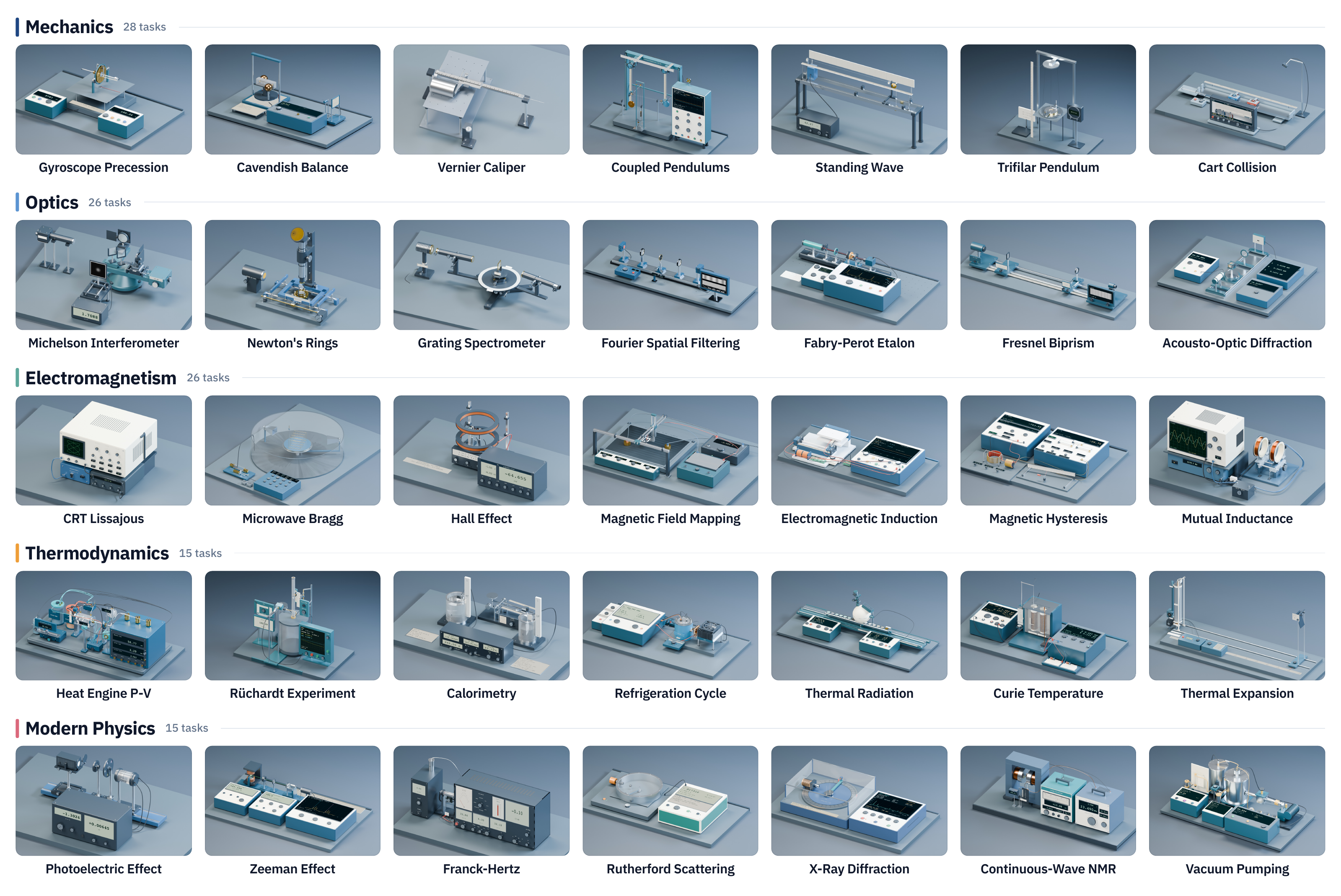}
  \caption{Overview of Physics First Exam (PFE). PFE tests whether frontier agents can complete foundational physics experiments under real-world constraints. It reconstructs 110 foundational experiments across five disciplines as interactive 3D laboratories driven by code, where even the strongest model--harness pair, GPT-6-Astra in Codex, completes only 50\% of the tasks.}
  \label{fig:teaser-figure}
\end{figure*}

Physics advances through two complementary pillars: theory and experiment.
Experiment comes both before and after theory: it acquires the data from which theory infers candidate laws, and it provides the only means of verifying those laws against the physical world.
In the emerging era of autonomous scientific discovery~\citep{Wang2023Nature,Coscientist,ChemCrow}, frontier large language model (LLM) agents have made rapid progress on the theoretical pillar: they can now solve Olympiad-level physics problems~\citep{OlympiadBench,GPQA,UGPhysics} and infer governing equations from pre-collected data~\citep{LLMSRBench}.
Yet theory alone does not constitute physical discovery: without experiment, these agents can neither acquire new data nor verify the laws they propose, and these laws remain plausible hypotheses that risk ``illusions of understanding''~\citep{Messeri2024Nature}.
Autonomous physical discovery therefore requires agents that can conduct experiments themselves, which raises a basic question:
\begin{researchquestion}
\centering\textbf{Can frontier agents complete foundational physics experiments under real-world constraints?}
\end{researchquestion}
We study this question on foundational physics experiments, the canonical experiments through which undergraduate students build core experimental skills~\citep{AAPT2014}.
They also serve as a first physics exam for agents: their governing laws and apparatus are well established, so a task requires no new theory and tests whether the agent can apply established theory and complete the experiment.

Discovering a physical law under real-world constraints demands far more than reasoning over given data.
However, existing efforts to evaluate LLM agents for such discovery simplify or omit the experimental procedure through which data are obtained and verified (Table~\ref{tab:benchmark-comparison}).
One line of work largely focuses on the theoretical pillar, where agents answer questions or infer governing equations from pre-collected data~\citep{ScienceQA,MMMU,GPQA,SciBench,OlympiadBench,PHYBench,PhysReason,UGPhysics,SeePhys,TPBench,PHYRD,SINDy,AIFeynman,LLMSRBench, MeasureBench}, omitting this procedure entirely.
Another line of work lets agents experiment in interactive environments~\citep{ScienceWorld,DiscoveryWorld,ScienceAgentBench,GravityBench,NewtonBench,DiscoverPhysics,LongChang,EmbodiedLab,PLE,AISLE}, yet typically relies on idealized simulators accessed through programmatic interfaces, which bypass the measurement errors and embodied constraints of a real laboratory.
Consequently, whether frontier agents can conduct a physics experiment under real-world constraints remains largely unexamined.

To fill this gap, we introduce \textbf{Physics First Exam (PFE)}, a benchmark of 110 foundational experiments from five disciplines, each reconstructed as an interactive 3D laboratory driven by code (Figure~\ref{fig:teaser-figure}).
Together, the laboratories comprise 116 classes of apparatus and 1,056 interactive objects.
PFE reconstructs each laboratory with visual, physical, and interaction fidelity.
At the visual level, each laboratory reproduces the appearance of real apparatus, so that every reading can be obtained through visual perception.
At the physical level, the governing laws of the experiment are implemented in code, so that the environment evolves according to real physical principles while incorporating realistic measurement errors.
At the interaction level, it is operated solely through a unified visual interface without privileged access, as a human experimenter operates a real laboratory.
Given only an experimental goal, agents must therefore carry out the entire experimental procedure themselves, from designing the experiment to obtaining a reliable measurement.
In selected laboratories we further alter known physical constants, so that target quantities must be measured and cannot be recalled from textbook knowledge.
An external verifier then accepts an answer only within a tight task-specific tolerance, so that only a properly conducted experiment yields a correct answer.
PFE is constructed in three parts: agents first build the 3D laboratory assets, an adversarial loop of constructor, solver, and auditor agents then authors and stress-tests each task, and human reviewers finally inspect it in the live environment, which ensures that each task is both solvable and verifiable.

We evaluate nine frontier model--harness pairs on PFE, covering both proprietary and open-weight models.
Even with the governing laws known and the apparatus provided, the strongest configuration, GPT-6-Astra with Codex, completes only 50\% of the experiments, while all open-weight models remain below 12\%.
Switching the agent harness changes the pass rate of the open-weight models by less than two percentage points.
Failure attribution further shows that the dominant cause of failure shifts with model capability.
Weaker models fail mainly at visual perception and embodied control: they misread the scene or cannot operate the apparatus before any measurement is made.
Stronger models pass this stage, yet over 80\% of the failures of the best model stem from experimental practice, most often from measurement errors left uncorrected.
Across all tiers, agents also occasionally submit answers that no measurement supports, such as memorized textbook constants.
These results indicate that reliable experimentation under real-world constraints, a prerequisite for physical law discovery, remains beyond current agents, and PFE provides a testbed for developing agents that can achieve it.

\section{The Physics First Exam Benchmark}
\label{sec:benchmark}

This section introduces Physics First Exam (PFE), a physically grounded benchmark that recreates 110 foundational physics experiments as interactive 3D laboratories driven by code.
We first contrast PFE with representative physics benchmarks (Table~\ref{tab:benchmark-comparison}) and summarize its composition across five disciplines in Section~\ref{sec:pfe-overview}.
After that, we detail our core design principles in Section~\ref{sec:pfe-properties}.
We then present the visual execution framework without privileged access together with our tolerance-based evaluation protocol in Section~\ref{sec:pfe-execution}.
Finally, we describe our three-part construction pipeline spanning modular 3D asset synthesis, adversarial task curation, and human review in Section~\ref{sec:pfe-construction}.

\begin{table}[t!]
  \centering
  \caption{Comparison of PFE with representative physics and scientific-agent benchmarks. Experimental Design: choosing measurement variables, experimental conditions, and sampling coverage to obtain unconfounded evidence. Visual Perception: extracting physical states and instrument readings from rendered RGB frames rather than symbolic readouts. Apparatus Control: operating laboratory instruments through visual coordinates rather than privileged text commands or simulator APIs. Error Mitigation: diagnosing and suppressing systematic biases and random measurement errors through calibration and repeated trials. Altered Physics: altering known physical constants or laws so that target quantities must be measured rather than recalled. \cmark: supported; \pmark: partial; \xmark: unsupported.}
  \label{tab:benchmark-comparison}
  \footnotesize
  \setlength{\tabcolsep}{5.2pt}
  \renewcommand{\arraystretch}{1.12}
  \begin{tabular}{l ccccc}
    \toprule
    \textbf{Benchmark} & \textbf{Experimental Design} & \textbf{Visual Perception} & \textbf{Apparatus Control} & \textbf{Error Mitigation} & \textbf{Altered Physics} \\
    \midrule
    \multicolumn{6}{l}{\textit{Static physics reasoning}} \\
    OlympiadBench~\citep{OlympiadBench} & \xmark & \xmark & \xmark & \xmark & \xmark \\
    UGPhysics~\citep{UGPhysics} & \xmark & \xmark & \xmark & \xmark & \xmark \\
    SeePhys~\citep{SeePhys} & \xmark & \pmark & \xmark & \xmark & \xmark \\
    MeasureBench~\citep{MeasureBench} & \xmark & \cmark & \xmark & \xmark & \xmark \\
    LLM-SRBench~\citep{LLMSRBench} & \xmark & \xmark & \xmark & \xmark & \pmark \\
    \midrule
    \multicolumn{6}{l}{\textit{Interactive physical law discovery}} \\
    Gravity-Bench~\citep{GravityBench} & \cmark & \xmark & \xmark & \xmark & \cmark \\
    NewtonBench~\citep{NewtonBench} & \cmark & \xmark & \xmark & \pmark & \cmark \\
    DiscoverPhysics~\citep{DiscoverPhysics} & \cmark & \xmark & \xmark & \xmark & \cmark \\
    LongChang~\citep{LongChang} & \cmark & \xmark & \pmark & \xmark & \cmark \\
    EmbodiedLab~\citep{EmbodiedLab} & \cmark & \pmark & \cmark & \pmark & \xmark \\
    \midrule
    \rowcolor{blue!8}
    \textbf{PFE (ours)} & \cmark & \cmark & \cmark & \cmark & \cmark \\
    \bottomrule
  \end{tabular}
\end{table}

\subsection{Task Overview}
\label{sec:pfe-overview}

\begin{figure}[!t]
  \centering
  \includegraphics[width=\textwidth]{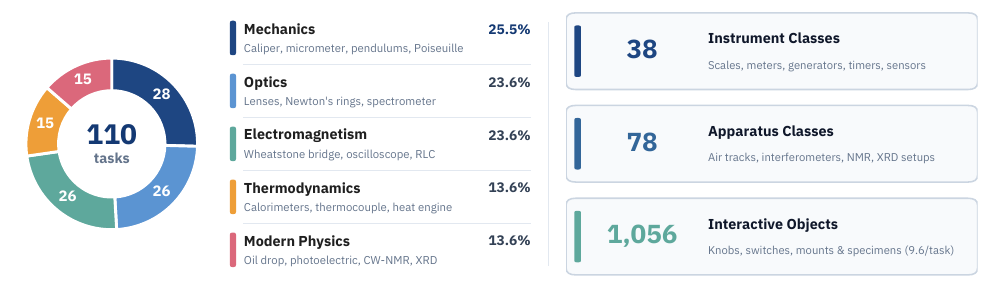}
  \caption{Distribution and scale of the 110 PFE tasks across five physics disciplines (left), alongside total counts of 38 instrument classes, 78 specialized apparatus classes, and 1,056 interactive scene objects (right).}
  \label{fig:pfe-scope}
\end{figure}

PFE comprises 110 standalone 3D physics experiment tasks spanning five core disciplines: mechanics, optics, electromagnetism, thermodynamics, and modern physics.
Figure~\ref{fig:pfe-scope} summarizes the task distribution and representative apparatus across these disciplines, while Table~\ref{tab:benchmark-comparison} positions PFE against existing benchmarks.
By using foundational experiments whose governing laws and apparatus are already known, PFE holds the theory fixed and attributes any failure to measurement itself.
Each task recreates a foundational laboratory experiment with its own apparatus setup, measurement procedure, and target physical quantity.
Specifically, each task consists of three components: an instruction, a 3D laboratory environment, and an external verifier.
The instruction specifies the experimental goal, action space, and execution constraints.
The 3D laboratory environment runs inside a sandbox powered by Three.js for visual rendering and custom backends for physical simulation.
Finally, the external verifier grades submitted answers using physical error tolerances.

\subsection{Design Principles}
\label{sec:pfe-properties}

To faithfully evaluate frontier agents in simulated environments, PFE is designed to provide a realistic environment for the entire experimental procedure spanning experimental design, apparatus operation, error mitigation, and data analysis under real-world constraints.
We therefore ground the simulation world through three progressive levels: visual, physical, and interactive, to achieve reconstruction fidelity, complemented by dedicated guarantees for verifiability and solvability.

\textbf{Visual.}
Real physical experimentation unfolds in a rich visual environment.
Evaluating laboratory competence faithfully therefore requires that agents perceive authentic instruments and physical cues directly from visual observations. To achieve visual fidelity, PFE reconstructs each foundational experiment as a high-fidelity 3D laboratory scene.
Grounded in real undergraduate physics laboratory materials, we model the geometry and appearance of benchtop instruments and apparatus in Three.js, preserving readable scales, dial pointers, waveforms, optical patterns, and 3D spatial depth so that every measurement relies on genuine visual perception.

\textbf{Physical.}
A static 3D appearance alone is insufficient: PFE requires a physically grounded engine that governs how real physical phenomena respond to arbitrary apparatus configurations and reflects every state change directly onto the observable instruments.
To achieve physical fidelity, each laboratory couples its 3D scene to a custom JavaScript-based programmatic physics engine that computes underlying physical evolution and live instrument feedback.
To faithfully evaluate error mitigation, these code-driven backends incorporate standard metrology imperfections~\citep{JCGM200,Taylor1997}, including both systematic errors (persistent biases requiring calibration) and random errors (seed-controlled stochastic fluctuations requiring repeated trials and averaging).
To prevent hacking via memorized textbook values, we alter known physical constants in selected code-driven laboratories and inform the agent in the prompt, forcing each target quantity to be determined empirically.

\textbf{Interactive.}
Beyond observing a scene and simulating physical evolution, completing an experiment requires an interactive world in which agents can actively inspect the laboratory and manipulate instruments.
To achieve interaction fidelity, we unify all environment interaction inside a purely visual observation and action space shared across every laboratory.
Agents perceive the laboratory solely through rendered RGB camera views, while operating the scene exclusively via an active camera for viewpoint control and a compact set of unified, low-level manipulation primitives grounded directly in visual coordinates (detailed in Section~\ref{sec:pfe-execution}).
This unified visual interface forces agents to visually locate controls, navigate 3D occlusions, and execute fine-grained apparatus manipulations just as a human would in a real laboratory.

\textbf{Verifiability and solvability.}
To ensure rigorous and fair evaluation across this three-level world, PFE pairs an outcome-based external verifier with visual solvability safeguards.
For verifiability, the verifier checks whether submitted physical quantities fall within tight task-specific error tolerances (detailed in Section~\ref{sec:pfe-execution}), so that only properly conducted experiments succeed.
For solvability, all task difficulty originates strictly from real experimental physics, and every task is validated with a golden trajectory confirming visual solvability.
To prevent inference latency from corrupting dynamic measurements, the simulation clock remains frozen between turns and advances only on explicit \texttt{wait} calls.
Finally, to prevent pure manual arithmetic slips from confounding data analysis, agents are provided with a client-side \texttt{calculate} tool supporting standard arithmetic, scientific functions, and column-wise statistical operations over recorded readings.

\subsection{Execution and Evaluation}
\label{sec:pfe-execution}

\begin{wrapfigure}{r}{0.46\textwidth}
  \vspace{-18pt}
  \centering
  \includegraphics[width=0.44\textwidth]{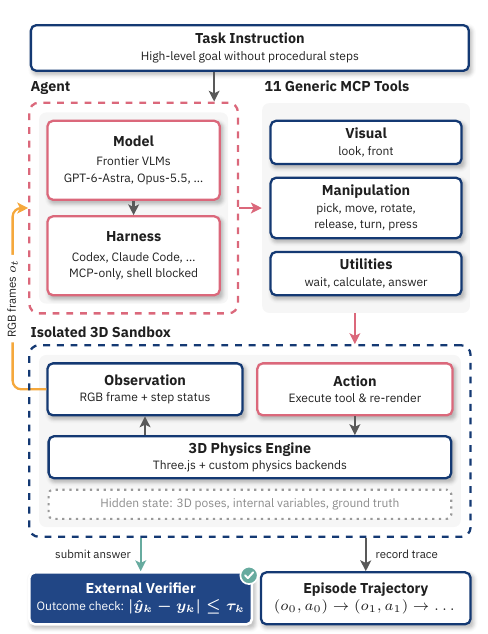}
  \caption{Execution framework of PFE. Given a goal-only instruction, a model--harness agent interacts with an isolated 3D sandbox via 11 generic MCP tools using RGB observations alone, while an external verifier grades the final answer.}
  \label{fig:execution-pipeline}
  \vspace{-10pt}
\end{wrapfigure}

As shown in Figure~\ref{fig:execution-pipeline}, the PFE execution framework consists of three modules: the agent, the isolated 3D sandbox, and the external verifier.

\textbf{Execution loop.}
Each episode runs as a closed visual loop between a frontier vision-language model paired with an agent harness (\eg Codex or Claude Code) and an isolated 3D sandbox built on Three.js and custom physics backends.
Specifically, native shell, filesystem, browser, web-search, and code-execution capabilities are disabled, and an auditing MCP bridge exposes strictly 11 generic tools across three categories:
\begin{itemize}[leftmargin=*]
  \item \textbf{Visual.} Camera-control tools for inspecting the scene from different viewpoints: \texttt{look} adjusts the camera angle and zoom, while \texttt{front} resets to the default front view.
  \item \textbf{Manipulation.} Six low-level action primitives for screen-grounded physical interaction: \texttt{pick}, \texttt{move}, \texttt{rotate}, and \texttt{release} grasp, translate, reorient, and release apparatus components, while \texttt{turn} and \texttt{press} operate knobs, switches, and buttons.
  \item \textbf{Utilities.} \texttt{wait} advances the simulation clock to observe dynamic evolution, \texttt{calculate} evaluates client-side arithmetic and column reductions over recorded readings, and \texttt{answer} submits final physical estimates to end the episode.
\end{itemize}

At each step, the agent observes the rendered $1280\times720$ RGB frame and minimal step status, selects a tool call, and sends it to the sandbox.
In response, the sandbox executes the action sequentially, updates the underlying physics state, and returns the newly rendered RGB frame.
This closed loop repeats until the agent invokes \texttt{answer} or exhausts the step budget.
Meanwhile, the sandbox archives the complete visual trajectory for offline failure attribution in Section~\ref{sec:failure-analysis}.

\textbf{Evaluation protocol.}
PFE uses an external outcome-based verifier as the evaluation criterion.
Specifically, for a task with $K \ge 1$ target physical quantities, ground-truth values $\{y_k\}_{k=1}^K$, and acceptance tolerances $\{\tau_k\}_{k=1}^K$, the verifier scores the agent's submitted estimates $\{\hat{y}_k\}_{k=1}^K$ as:
\begin{equation}
  s = \prod_{k=1}^{K} \mathbb{I}\!\left(|\hat{y}_k - y_k| \le \tau_k\right) \in \{0, 1\},
  \label{eq:verifier-score}
\end{equation}
where $\mathbb{I}(\cdot)$ denotes the indicator function.
Each tolerance $\tau_k$ is calibrated to apparatus resolution and physical measurement uncertainty, and is tighter than the modeled systematic biases and altered hidden constants, so that only a properly conducted experiment yields a correct answer.

\FloatBarrier
\begin{figure}[!t]
  \centering
  \includegraphics[width=\textwidth]{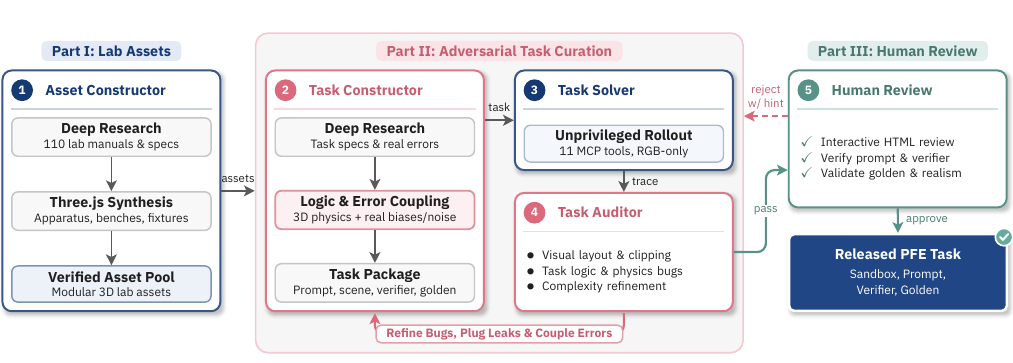}
  \caption{Three-part PFE task construction pipeline. \textbf{Part~I} synthesizes modular 3D laboratory assets; \textbf{Part~II} refines each task through an adversarial constructor--solver--auditor loop checking layout, physics logic, and complexity; \textbf{Part~III} conducts interactive HTML human review, either returning rejected tasks with hints to Part~II or approving them for release.}
  \label{fig:hardening-pipeline}
\end{figure}

\subsection{Task Construction Pipeline}
\label{sec:pfe-construction}

As shown in Figure~\ref{fig:hardening-pipeline}, we build the 110 PFE tasks through a three-part pipeline spanning modular 3D asset synthesis, adversarial task curation, and human review.

\textbf{Lab assets construction.}
An asset constructor agent first researches laboratory manuals and hardware specifications for the 110 experiments, synthesizing modular Three.js assets such as instruments, optical benches, mounts, and fixtures.
Specifically, separating asset construction from task authoring preserves the mechanical and visual accuracy of each component without coupling 3D modeling to task-specific complexity.
This stage yields a verified pool of reusable laboratory assets shared across experiments.

\textbf{Adversarial task curation loop.}
Building on this asset pool, we construct and refine each task through an iterative three-agent loop comprising a task constructor, a task solver, and a task auditor.
Specifically, the task constructor researches experiment specifications and real-world error sources following our design principles (Section~\ref{sec:pfe-properties}), coupling task logic with systematic and random errors.
It then packages four artifacts: a high-level task prompt, a Three.js sandbox scene, an external verifier, and a golden action trajectory confirming visual solvability.
Next, the unprivileged task solver executes the candidate task inside the sandbox independently.
To avoid self-audit bias, the task auditor separately inspects the solver's execution trace together with the task prompt and scene logic.
This audit checks three axes: (i) visual layout for mesh clipping or rendering artifacts under illegal actions, (ii) task logic for physics backend or verifier bugs, and (iii) complexity refinement to eliminate shortcuts and incorporate missing real-world errors.
If the auditor identifies any flaw or refinement opportunity, it returns diagnostic feedback to the task constructor for another iteration.
Only candidate tasks passing this audit advance to human review.

\textbf{Human review.}
Because Three.js natively supports interactive HTML scenes, human reviewers directly inspect and manipulate each live 3D environment.
In addition, reviewers verify the task prompt, verifier robustness, and rendered golden rollout video to validate both physical realism and visual solvability.
If any issue remains, reviewers return the task with a targeted hint to the adversarial task curation loop for further refinement.
Otherwise, they approve it as a released PFE task.

\section{Experiments}
\label{sec:experiments}

In this section, we evaluate frontier vision-language models across agent harnesses on all 110 PFE tasks.
We first summarize the experimental setup in Section~\ref{sec:exp-setup}, and then report our main results in Section~\ref{sec:main-results}.

\subsection{Experimental Setup}
\label{sec:exp-setup}

\begin{table*}[t!]
  \centering
  \caption{Main results on Physics First Exam (PFE) across all 110 tasks. Pass rates (\%) are reported overall and by physics discipline, alongside average Steps, Tokens (M), and cache-aware API Cost (USD) per task. The best value in each column is in \textbf{bold} and the second best is \underline{underlined}. $^\dagger$Open-weight model.}
  \label{tab:main-results}
  \footnotesize
  \setlength{\tabcolsep}{4.6pt}
  \renewcommand{\arraystretch}{1.14}
  \begin{tabular}{@{}l l c ccccc c c c@{}}
    \toprule
    \multirow{2}{*}{\textbf{Model}} & \multirow{2}{*}{\textbf{Harness}} & \textbf{Overall} & \textbf{Mech.} & \textbf{Optics} & \textbf{EM} & \textbf{Thermo.} & \textbf{Modern} & \textbf{Steps} & \textbf{Tokens} & \textbf{Cost} \\
    & & \textbf{(\%)} & \textbf{(28)} & \textbf{(26)} & \textbf{(26)} & \textbf{(15)} & \textbf{(15)} & \textbf{(\#)} & \textbf{(M)} & \textbf{(\$)} \\
    \midrule
    \modelicon{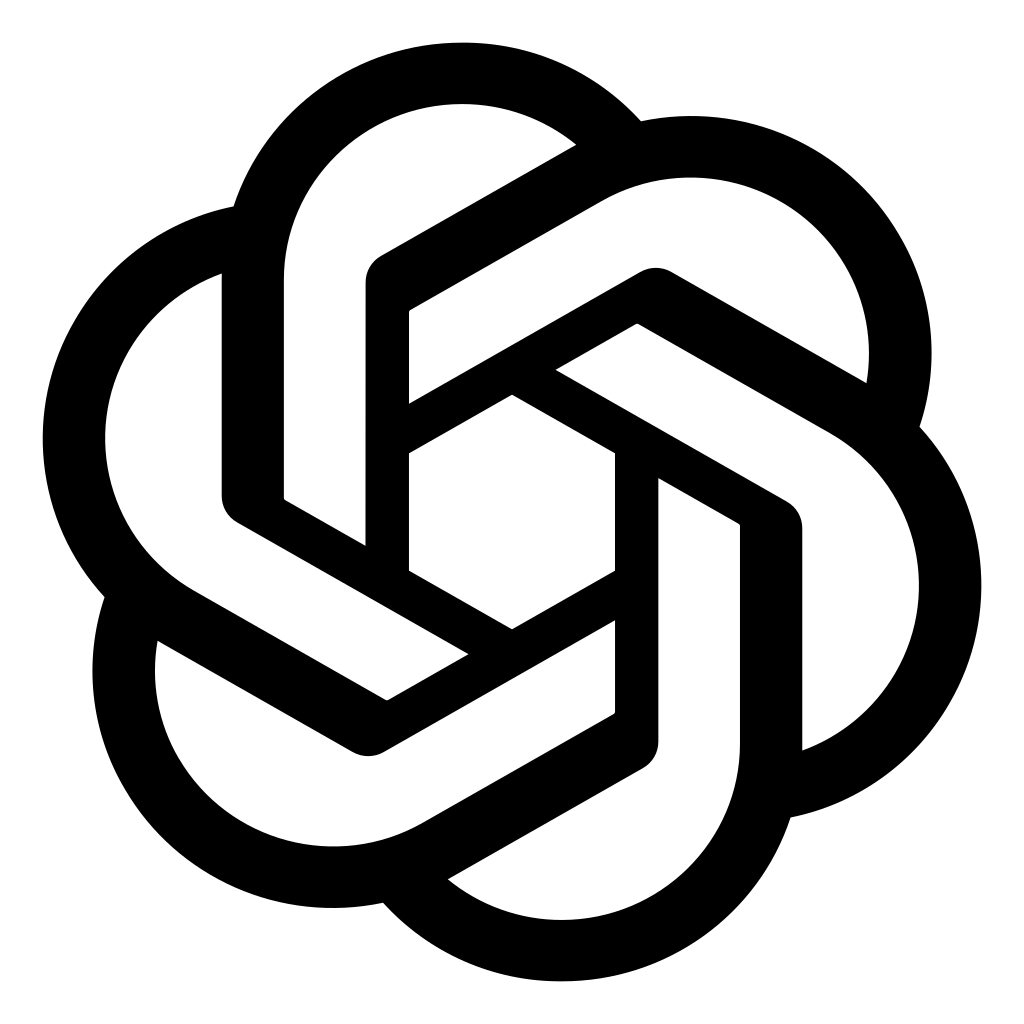}{GPT-6-Astra} & Codex & \cellcolor{blue!40}\textbf{50.0} & \textbf{39.3} & \textbf{65.4} & \textbf{46.2} & \underline{40.0} & \underline{60.0} & \textbf{131.8} & \textbf{5.95} & 14.59 \\
    \modelicon{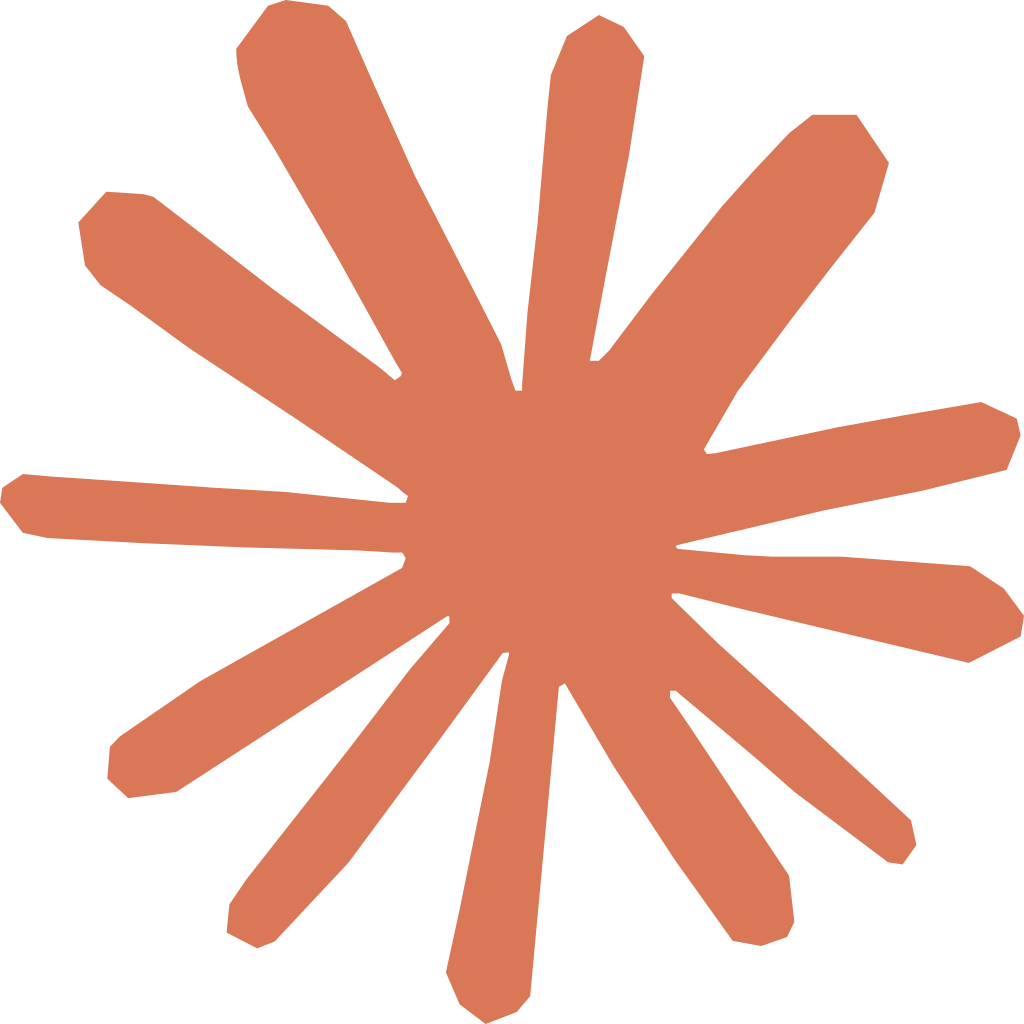}{Claude-Opus-5.5} & Claude Code & \cellcolor{blue!34}\underline{43.6} & \underline{32.1} & \underline{53.8} & \underline{38.5} & \textbf{46.7} & 53.3 & 294.2 & 10.13 & 11.98 \\
    \modelicon{gpt.png}{GPT-6.1-Sol} & Codex & \cellcolor{blue!28}36.4 & 25.0 & 42.3 & 23.1 & \underline{40.0} & \textbf{66.7} & 152.8 & \underline{7.07} & 2.95 \\
    \midrule
    \modelicon{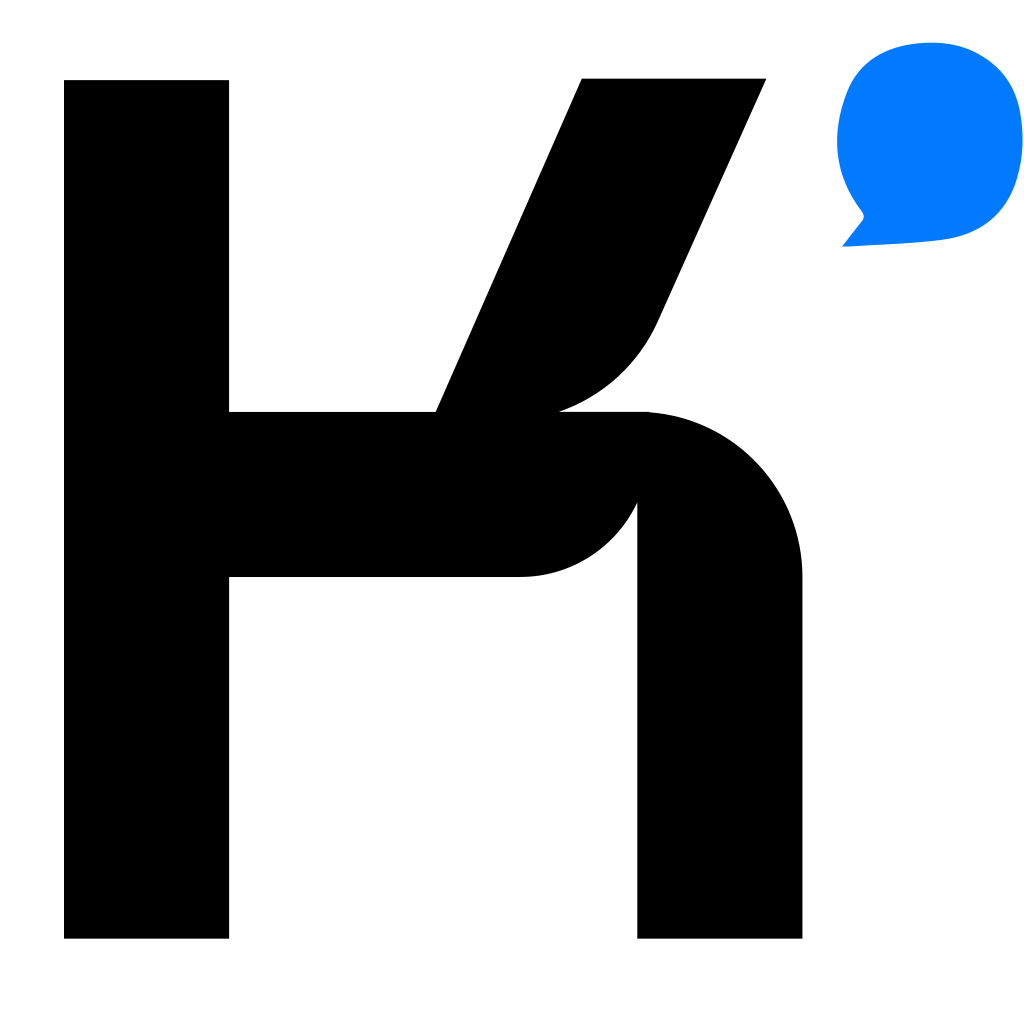}{Kimi-K3.1$^\dagger$} & Claude Code & \cellcolor{blue!14}11.8 & 10.7 & 15.4 & 7.7 & 0.0 & 26.7 & \underline{150.5} & 8.25 & 3.21 \\
    \modelicon{kimi.png}{Kimi-K3.1$^\dagger$} & Codex & \cellcolor{blue!12}10.9 & 7.1 & 7.7 & 3.8 & 13.3 & 33.3 & 153.3 & 8.20 & 3.32 \\
    \modelicon{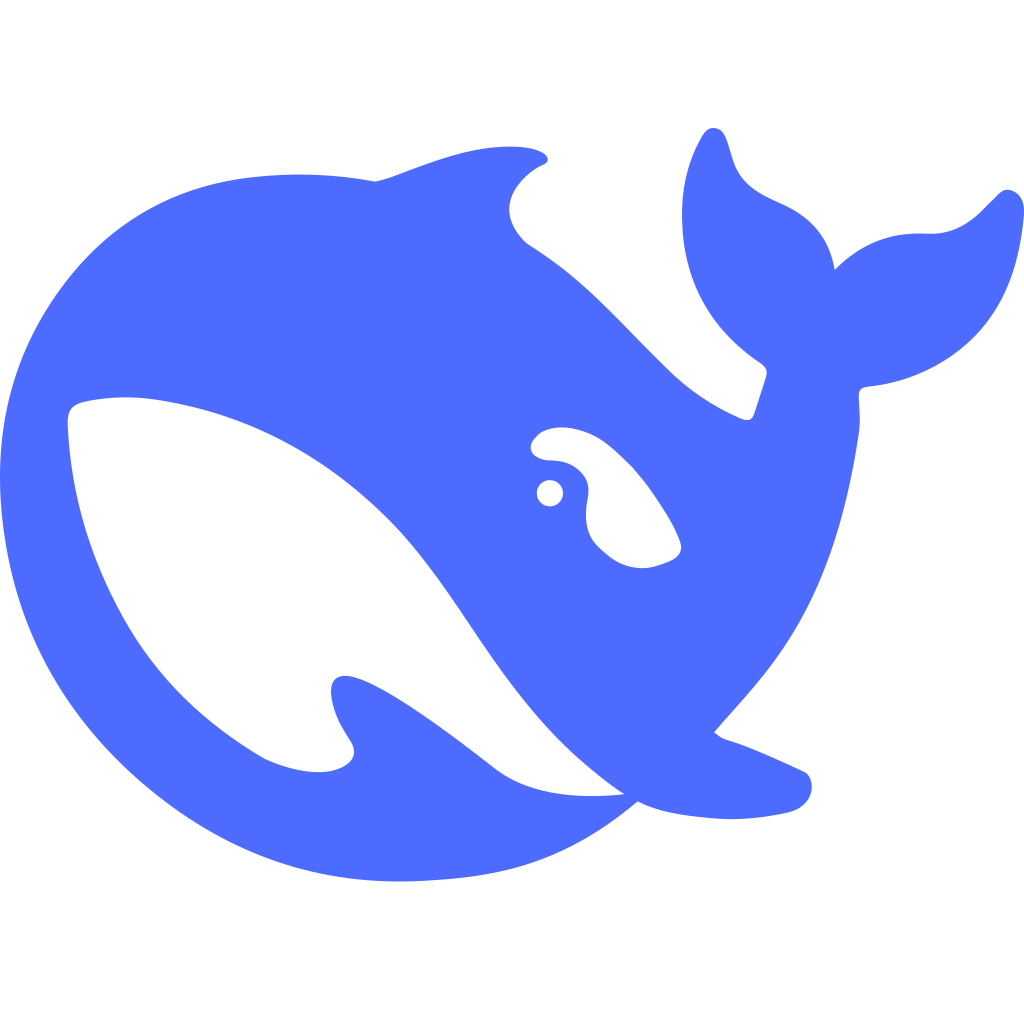}{DeepSeek-V4.1-Flash$^\dagger$} & Codex & \cellcolor{blue!11}10.0 & 10.7 & 15.4 & 11.5 & 0.0 & 6.7 & 280.6 & 14.16 & \underline{0.95} \\
    \modelicon{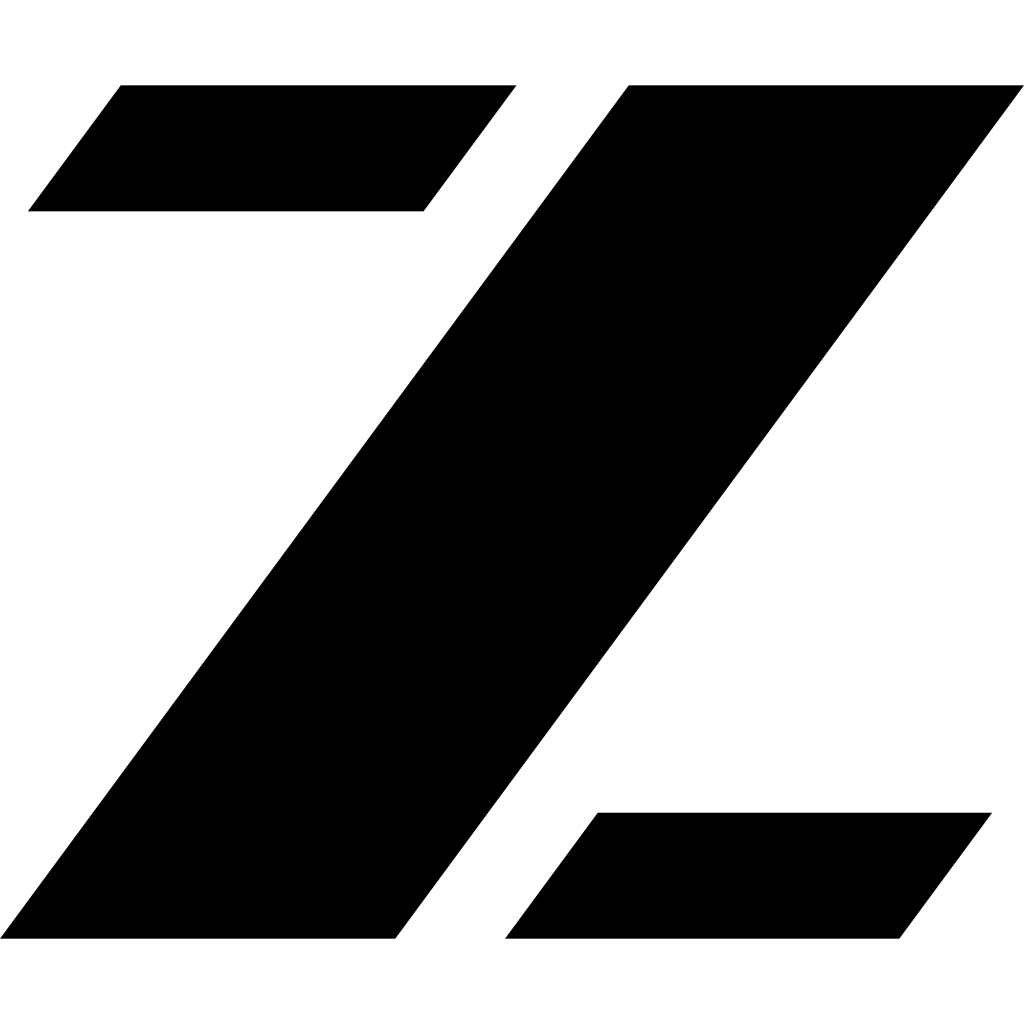}{GLM-5.3-Flash$^\dagger$} & Codex & \cellcolor{blue!10}9.1 & 7.1 & 15.4 & 7.7 & 6.7 & 6.7 & 304.3 & 16.74 & \textbf{0.82} \\
    \modelicon{deepseek.png}{DeepSeek-V4.1-Flash$^\dagger$} & Claude Code & \cellcolor{blue!8}8.2 & 10.7 & 11.5 & 7.7 & 0.0 & 6.7 & 408.3 & 18.71 & 1.61 \\
    \modelicon{zai.png}{GLM-5.3-Flash$^\dagger$} & Claude Code & \cellcolor{blue!8}8.2 & 3.6 & 19.2 & 7.7 & 0.0 & 6.7 & 244.9 & 14.18 & 2.23 \\
    \bottomrule
  \end{tabular}
\end{table*}

\begin{figure*}[t!]
  \centering
  \includegraphics[width=\textwidth]{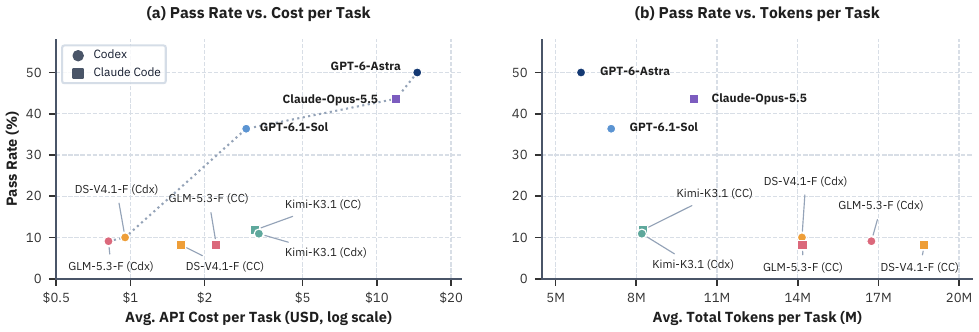}
  \caption{Cost and token efficiency on PFE across all nine model--harness pairs. \textbf{(a)} Pass rate versus cache-aware API cost per task (log scale), with the dotted curve tracing the cost--accuracy Pareto frontier. \textbf{(b)} Pass rate versus average total tokens per task (input plus output, in millions).}
  \label{fig:main-results-overview}
\end{figure*}

\textbf{Models and harnesses.}
We evaluate nine model--harness pairs across two widely used agent harnesses, Codex and Claude Code.
The evaluation covers three proprietary frontier models, GPT-6-Astra, Claude-Opus-5.5, and GPT-6.1-Sol, together with three open-weight models: Kimi-K3.1, DeepSeek-V4.1-Flash, and GLM-5.3-Flash.
For open-weight models, we evaluate each backbone under both Codex and Claude Code with identical task instances and sandbox interfaces to isolate harness effects.

\textbf{Execution budget and configuration.}
Across the 110 golden trajectories, the mean length is 152.7 steps and the maximum is 249 steps.
Therefore, we set a uniform execution budget of 500 cumulative tool calls per episode, which is more than twice the maximum golden length.
This budget provides ample room for visual alignment and error recovery while truncating infinite loops.
Across all harnesses, automatic context compaction is fixed at 95k tokens, reasoning effort is set to high, and each agent is allowed a single attempt per task without resets.

\textbf{Evaluation metrics.}
Following Equation~\eqref{eq:verifier-score}, our primary metric is binary Pass Rate (\%), reported both overall and per discipline across mechanics, optics, electromagnetism, thermodynamics, and modern physics.
We also report per-task resource usage: environment steps (\textbf{Steps}), total input plus output tokens in millions (\textbf{Tokens}), and cache-aware API cost in USD (\textbf{Cost}).

\subsection{Main Results}
\label{sec:main-results}

We report overall and per-discipline pass rates alongside average step, token, and API cost per task across all nine model--harness pairs in Table~\ref{tab:main-results}, and plot pass rate against per-task cost and token usage in Figure~\ref{fig:main-results-overview}.

\textbf{Agents struggle to complete foundational physics experiments.}
As shown in Table~\ref{tab:main-results}, GPT-6-Astra in Codex achieves the highest pass rate at 50.0\%, followed by Claude-Opus-5.5 in Claude Code at 43.6\% and GPT-6.1-Sol in Codex at 36.4\%.
In contrast, all six open-weight model--harness pairs remain below 12\%, trailing the leading proprietary model by more than 38 percentage points.
Even though the governing physical laws and apparatus are provided for every task, current frontier agents still fail on at least half of these foundational experiments.

\textbf{Cost and token efficiency diverge sharply.}
As shown in Figure~\ref{fig:main-results-overview}, higher accuracy comes with a steep API cost increase along the Pareto frontier: GPT-6.1-Sol reaches 36.4\% at \$2.95 per task, whereas GPT-6-Astra reaches 50.0\% at \$14.59 (4.9$\times$).
However, token and step efficiency follow the opposite trend.
GPT-6-Astra solves half of the benchmark using the fewest tokens (5.95M) and interaction steps (131.8) per task, whereas Flash-tier open-weight models have the lowest API cost (\$0.82 to \$2.23) due to cheaper token pricing yet burn 14.16M to 18.71M tokens (2.4$\times$ to 3.1$\times$ more) while solving at most 10.0\%.

\textbf{Agent harnesses have limited aggregate impact.}
Holding the backbone fixed across Kimi-K3.1, DeepSeek-V4.1-Flash, and GLM-5.3-Flash, switching between Codex and Claude Code shifts aggregate pass rate by only 0.9 to 1.8 percentage points.
Specifically, Kimi-K3.1 moves from 10.9\% to 11.8\%, DeepSeek-V4.1-Flash from 10.0\% to 8.2\%, and GLM-5.3-Flash from 9.1\% to 8.2\%.
This narrow band confirms that the primary bottleneck lies in model capability rather than agent scaffolding.

\section{Analysis}
\label{sec:analysis}

\subsection{Failure Attribution}
\label{sec:failure-analysis}

\begin{figure*}[t!]
  \centering
  \includegraphics[width=\textwidth]{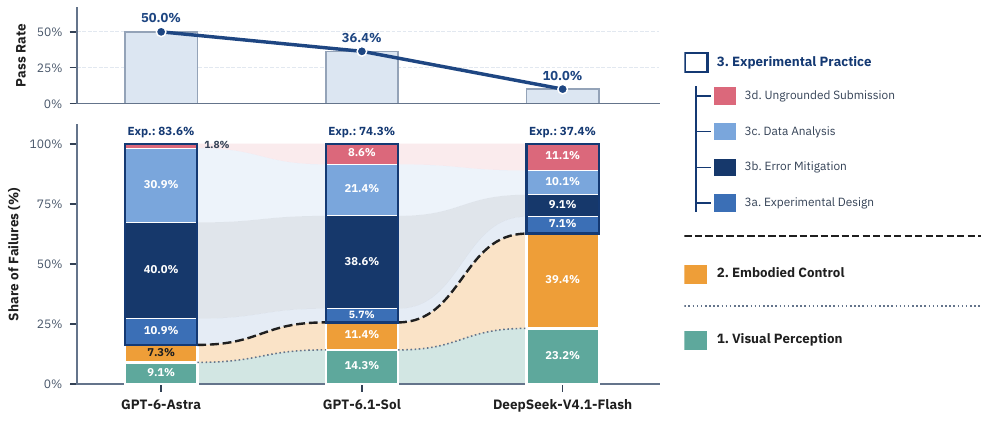}
  \caption{Pass rate (top) and root-cause failure attribution (bottom) across GPT-6-Astra, GPT-6.1-Sol, and DeepSeek-V4.1-Flash. As pass rate drops from 50.0\% to 10.0\%, failures shift monotonically from experimental practice (83.6\% to 37.4\%, framed in navy) toward embodied control (7.3\% to 39.4\%) and visual perception (9.1\% to 23.2\%).}
  \label{fig:failure-attribution}
\end{figure*}

To diagnose why agents fail on PFE, we perform trajectory-level root-cause attribution over unsuccessful runs from three models spanning distinct capability tiers: the top-performing GPT-6-Astra, the mid-tier GPT-6.1-Sol, and the lower-performing DeepSeek-V4.1-Flash.
Each failed trajectory is assigned a single primary root cause under a three-pillar taxonomy aligned with our design principles in Section~\ref{sec:pfe-properties} and established experimental physics laboratory frameworks~\citep{AAPT2014,Zwickl2015}:

\begin{itemize}[leftmargin=1.3em, itemsep=3pt, topsep=3pt]
  \item \textbf{Visual Perception.} Failures in extracting physical state or quantitative readings from raw RGB frames, including misreading scales, pointers, or interference fringes, miscounting dynamic events, keeping occluded viewpoints, or misjudging 3D contact geometry.
  \item \textbf{Embodied Control.} Failures in operating laboratory apparatus through low-level interface primitives, including confusing control affordances, violating mechanical range or contact constraints, overshooting or looping during alignment, or recording readings before steady state.
  \item \textbf{Experimental Practice.} Failures in executing a valid physical experiment despite functioning perception and control, divided into four sub-categories:
  \begin{enumerate}[label=\textbf{(\alph*)}, leftmargin=1.6em, itemsep=2pt, topsep=2pt]
    \item \textbf{Experimental Design:} Failure to choose measurement variables, experimental conditions, and sampling coverage that provide sufficient, unconfounded evidence to determine the target physical quantity. This includes insufficient independent conditions, omitted physical regimes or branches, and confounded comparisons.
    \item \textbf{Error Mitigation:} Leaving systematic or random errors uncorrected (Section~\ref{sec:pfe-properties}), including omitting zero-offset calibration, background or drift subtraction, gain correction, or repeated averaging.
    \item \textbf{Data Analysis:} Collecting valid measurements but applying wrong physical formulas, flawed curve fitting or inversion, or erroneous unit conversions.
    \item \textbf{Ungrounded Submission:} Submitting answers that no measurement supports, such as memorized textbook constants or unverified guesses.
  \end{enumerate}
\end{itemize}

We compare the resulting failure distributions across the three capability tiers in Figure~\ref{fig:failure-attribution}, revealing three main findings.

\textbf{As model capability increases, bottlenecks shift from interaction to experimental practice.}
As pass rate rises from DeepSeek-V4.1-Flash at 10.0\% to GPT-6.1-Sol at 36.4\% and GPT-6-Astra at 50.0\%, failures in visual perception and embodied control drop steadily from 62.6\% to 25.7\% and 16.4\%, with visual perception falling from 23.2\% to 14.3\% and 9.1\% and embodied control falling from 39.4\% to 11.4\% and 7.3\%.
Thus, weaker models fail mainly before any measurement is made: they misread the scene or cannot operate the apparatus reliably.
Conversely, stronger models overcome basic interface barriers and fail predominantly at the experiment itself, with experimental practice accounting for over 80\% of failures on GPT-6-Astra (83.6\%, compared with 74.3\% on GPT-6.1-Sol and 37.4\% on DeepSeek-V4.1-Flash).

\textbf{Frontier models struggle under non-ideal laboratory conditions.}
Within experimental practice, error mitigation is the single largest bottleneck for higher-performing models, reaching 40.0\% on GPT-6-Astra and 38.6\% on GPT-6.1-Sol, compared with 9.1\% on DeepSeek-V4.1-Flash.
Even when stronger agents operate apparatus reliably, they routinely leave systematic and random measurement errors uncorrected, omitting zero-offset calibration, background subtraction, cross-condition recalibration, or repeated averaging under stochastic noise.
This failure concentration directly validates our physical-fidelity design: stronger agents break down once imperfect instruments introduce realistic systematic and random errors that must be diagnosed and suppressed.

\begin{figure*}[t!]
  \centering
  \includegraphics[width=\textwidth]{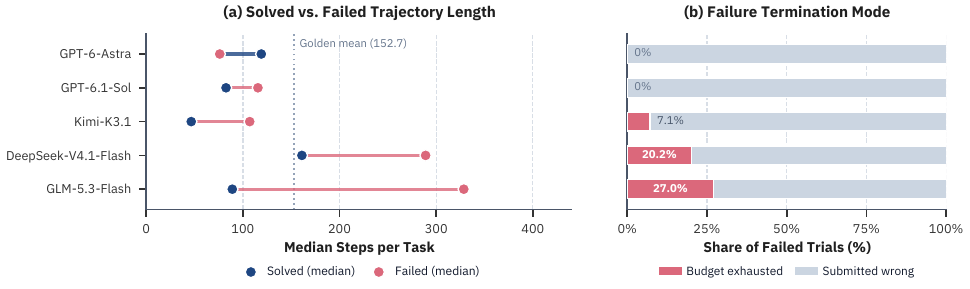}
  \caption{Execution dynamics across five models evaluated under the Codex harness, ordered by pass rate. \textbf{(a)} Median environment steps on solved versus failed trials, with the dotted line marking the 152.7-step golden mean. \textbf{(b)} Share of failed trials terminating from exhausting the 500-call budget versus submitting an incorrect answer.}
  \label{fig:execution-dynamics}
\end{figure*}

\textbf{Ungrounded submissions remain unresolved.}
Ungrounded submissions decrease as models become stronger, falling from 11.1\% on DeepSeek-V4.1-Flash to 8.6\% on GPT-6.1-Sol and 1.8\% on GPT-6-Astra, yet they are not fully eliminated even in the strongest model.
Rather than admitting measurement failure or gathering valid readings, agents across all tiers still occasionally submit answers that no measurement supports, such as memorized textbook constants or fabricated estimates.
This persistence shows that empirical faithfulness remains an open challenge for autonomous experimental agents.

\subsection{Execution Dynamics}
\label{sec:execution-dynamics}

Motivated by the wide gap in token consumption across models in Table~\ref{tab:main-results}, we further inspect trajectory lengths and termination modes on solved versus failed trials across the five models evaluated under the Codex harness.
We compare median steps on solved and failed trials alongside the proportion of failures that exhaust the 500-call tool budget in Figure~\ref{fig:execution-dynamics}.

\textbf{Weaker models frequently stall in unproductive execution loops.}
Across four of the five models, failed trajectories consume 1.4$\times$ to 3.7$\times$ more steps than solved trajectories at the median, with median failure length rising sharply from 76 steps on GPT-6-Astra and 115.5 steps on GPT-6.1-Sol to 289 steps on DeepSeek-V4.1-Flash and 328.5 steps on GLM-5.3-Flash.
Correspondingly, Figure~\ref{fig:execution-dynamics}(b) shows a monotonic increase in budget exhaustion from 0\% on GPT-6-Astra and GPT-6.1-Sol to 7.1\% on Kimi-K3.1, 20.2\% on DeepSeek-V4.1-Flash, and 27.0\% on GLM-5.3-Flash.
Consistent with Section~\ref{sec:failure-analysis}, deficits in visual perception and embodied control trap weaker agents in repeated cycles of viewpoint exploration and coarse apparatus adjustment without converging on valid states, inflating token usage until they ultimately fail.

\section{Related Work}
\label{sec:related-work}

\textbf{Physics Benchmarks for LLMs and VLMs.}
Mirroring the two pillars of physics, existing benchmarks for large language and vision-language models divide into theoretical reasoning and experimental perception.
On the theoretical side, a rich line of work evaluates symbolic derivation and textbook problem solving, progressing from multimodal STEM comprehension~\citep{ScienceQA,MMMU} to undergraduate, graduate, and competition-level physics~\citep{GPQA,SciBench,OlympiadBench,UGPhysics}, and more recently to holistic physical reasoning~\citep{PHYBench,PhysReason} and research-level derivations~\citep{TPBench,PHYRD}.
On the experimental side, benchmarks remain far sparser, focusing mainly on passive physical understanding from fixed images and videos~\citep{PhysBench,SeePhys}, while MeasureBench~\citep{MeasureBench} isolates fine-grained dial and scale reading from static instrument snapshots.
Yet despite covering broad physical principles and passive visual perception, these benchmarks supply pre-specified problems or pre-collected visual observations, omitting the sequential experimental design, closed-loop apparatus operation, and error mitigation required to obtain valid measurements.

\textbf{Autonomous Scientific Discovery Systems and Benchmarks.}
To move beyond static problem solving, another active research line develops and evaluates autonomous agents that formulate hypotheses, select experiments, and infer governing laws.
In data-driven equation discovery, methods such as SINDy~\citep{SINDy} and AI Feynman~\citep{AIFeynman} recover analytical laws from numerical trajectories, while LLM-SRBench~\citep{LLMSRBench} benchmarks LLM-based symbolic discovery on pre-collected datasets.
Moving to active exploration, general interactive science environments such as ScienceWorld~\citep{ScienceWorld} and DiscoveryWorld~\citep{DiscoveryWorld} require multi-step experimentation, whereas physics-focused testbeds, including Gravity-Bench~\citep{GravityBench}, NewtonBench~\citep{NewtonBench}, DiscoverPhysics~\citep{DiscoverPhysics}, and LongChang~\citep{LongChang}, allow agents to query dynamic systems and uncover perturbed or hidden physical laws without relying on memorized formulas.
In neighboring domains, autonomous agent systems and benchmarks further study scientific reasoning, programmatic discovery, and closed-loop experimental decision-making across chemistry, biology, and broader research workflows~\citep{Coscientist,ChemCrow,LabBench,ScienceAgentBench,AISLE}.
However, while effective for testing hypothesis generation and experimental planning, these environments primarily rely on privileged text commands, simulator APIs, or direct numerical readouts, even when incorporating observational noise or simplified object interactions, rather than full visually grounded apparatus operation and mitigation of realistic measurement errors.

\textbf{Interactive Visual and Embodied Environments.}
In parallel, a third research line evaluates agents that perceive raw observations and act directly within interactive digital, engineering, and physical environments.
In digital domains, benchmarks assess agents operating software repositories~\citep{SWEbench} and graphical user interfaces from raw screen observations~\citep{OSWorld}.
In engineering and embodied settings, recent suites span long-horizon physical engineering design~\citep{PLE} as well as 3D simulation platforms and robotic control benchmarks under realistic sensorimotor constraints~\citep{ThreeDWorld,Behavior1K,EFE}, alongside automated synthesis and video-to-simulation pipelines for scaling virtual task construction~\citep{GenSim,LabTwoSim}.
Most closely related to PFE, EmbodiedLab~\citep{EmbodiedLab} evaluates robotic manipulation and camera-based instrument reading across simulated science laboratories, incorporating instrument noise, quantization, and instance-level parameter resampling.
Whereas digital and general embodied benchmarks do not target foundational physics experimentation, EmbodiedLab tightly couples scientific inquiry with contact-rich robotic manipulation and varies instance-specific properties rather than perturbing known physical constants.
PFE takes a complementary focus: across 110 code-driven 3D physics laboratories, it retains canonical governing-law forms while abstracting away low-level robot joint control into 11 generic tools within a unified, unprivileged visual interface (Table~\ref{tab:benchmark-comparison}, Section~\ref{sec:benchmark}).
By pairing this interface with selective perturbations of known physical constants and physically grounded models of systematic biases and random noise, PFE requires agents to calibrate persistent offsets and reduce stochastic fluctuations through repeated trials, isolating empirical experimentation as a prerequisite for physical law discovery.

\section{Conclusion}
\label{sec:conclusion}

We presented Physics First Exam (PFE), a physically grounded benchmark that recreates 110 foundational physics experiments across five disciplines as interactive 3D laboratories driven by code.
By requiring agents to configure, calibrate, and read apparatus through a unified visual interface without privileged access, PFE tests a prerequisite for physical law discovery: whether frontier agents can complete physics experiments from start to finish.
Across nine model--harness pairs, leading agents solve at most half of the benchmark, while switching agent harnesses has minimal aggregate impact.
Trajectory attribution further reveals a clear shift across capability tiers: weaker models fail mainly before any measurement is made due to visual perception and embodied control deficits, whereas stronger models fail predominantly in experimental practice, most often leaving systematic and random measurement errors uncorrected, while ungrounded submissions remain unresolved.
These findings indicate that reliable experimentation remains beyond current agents, and PFE provides a testbed for developing agents that can meet it.
\label{main-text-end}

\clearpage
\bibliographystyle{assets/plainnat}
\bibliography{example_paper}

\clearpage
\appendix
\counterwithin{figure}{section}
\counterwithin{table}{section}
\startcontents[appendix]

\begin{tcolorbox}[
  enhanced, frame hidden, colback=metabg!10, arc=8pt,
  left=0.55cm, right=0.55cm, top=0.45cm, bottom=0.45cm,
  before skip=0pt, after skip=14pt
]
  {\fontsize{18pt}{22pt}\selectfont\sffamily\bfseries Appendix}
\end{tcolorbox}

\begin{tcolorbox}[
  enhanced, colback=pfebg, colframe=pfenavy!35,
  colbacktitle=pfenavy!10, coltitle=pfenavy,
  fonttitle=\normalsize\sffamily\bfseries,
  title={Contents of the Appendix},
  boxrule=0.65pt, arc=5pt,
  left=14pt, right=14pt, top=6pt, bottom=14pt,
  toptitle=6pt, bottomtitle=6pt,
  before skip=4pt, after skip=0pt
]
  \printcontents[appendix]{}{1}{\setcounter{tocdepth}{2}}
\end{tcolorbox}

\clearpage
\section{Benchmark Composition and Task Catalog}
\label{apdx:benchmark-catalog}

\subsection{Discipline Coverage}
\label{apdx:discipline-overview}

\begin{figure}[htbp]
  \centering
  \includegraphics[width=\textwidth]{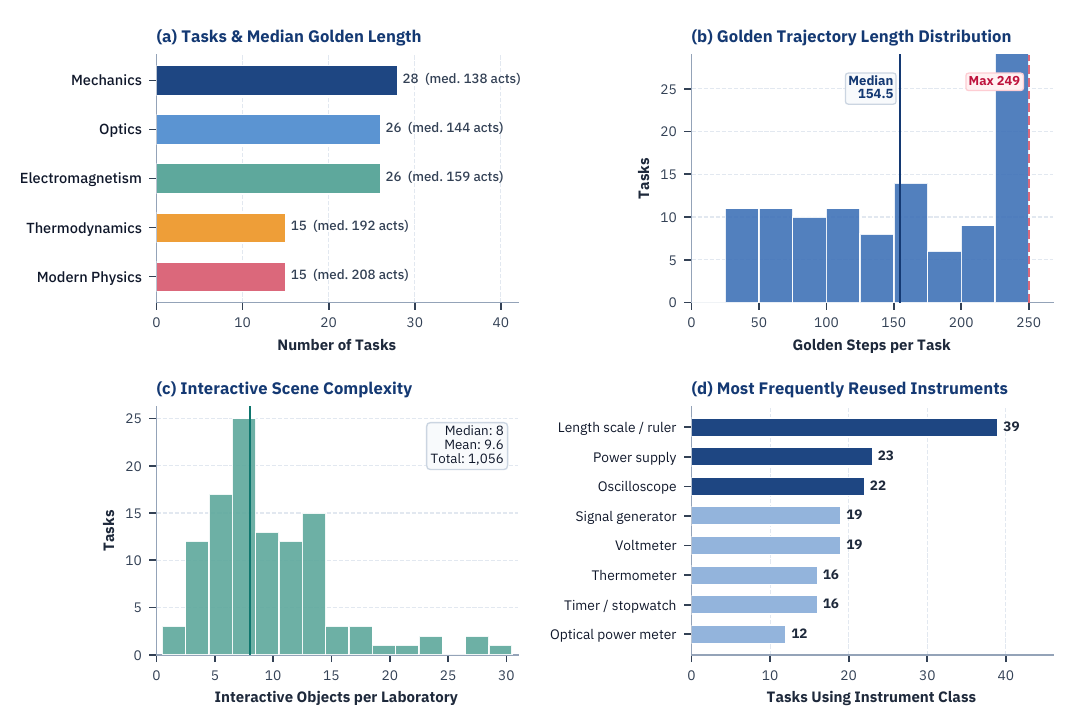}
  \caption{Overview of PFE benchmark composition and complexity. \textbf{(a)} Task counts and median golden step lengths across the five physics disciplines. \textbf{(b)} Distribution of golden trajectory lengths across all 110 tasks, with a mean of 152.7, a median of 154.5, and a maximum of 249. \textbf{(c)} Distribution of interactive objects per 3D laboratory, with a median of 8 and a mean of 9.6. \textbf{(d)} Eight most frequently reused general instrument classes.}
  \label{fig:apdx-composition}
\end{figure}

Physics First Exam comprises 110 foundational physics experiments spanning five disciplines: 28 tasks in mechanics, 26 in optics, 26 in electromagnetism, 15 in thermodynamics, and 15 in modern physics.
Across these interactive 3D laboratories, PFE models 116 functional apparatus classes and 1,056 interactive scene objects.
Figure~\ref{fig:apdx-composition} summarizes the task distribution, golden trajectory lengths, interactive scene complexity, and top reused instruments across the benchmark.

Table~\ref{tab:apdx-discipline-summary} reports the discipline-level breakdown of task counts, apparatus coverage, interactive object totals, and median golden trajectory lengths.
Every golden trajectory finishes within 249 steps, with a mean of 152.7 steps and a median of 154.5.
Among the 1,056 interactive objects, 593 support \texttt{turn} across 109 tasks, 383 support \texttt{press} across 107 tasks, and 85 support \texttt{pick} across 41 tasks, while five objects support more than one manipulation primitive.
Requiring agents to complete such multi-step laboratory projects autonomously from initial setup to final answer parallels recent end-to-end agentic evaluations~\citep{Chen2026HandsOffBench}.

\begin{table}[htbp]
  \centering
  \caption{Discipline-level composition of PFE across all 110 foundational physics experiments. \textbf{Inst.} and \textbf{Asm.} denote distinct general instrument classes and specialized apparatus assemblies used within each discipline; \textbf{Int. Obj.} denotes total interactive scene objects; \textbf{Ref. Med.} denotes the median public action count of the reference trajectories.}
  \label{tab:apdx-discipline-summary}
  \small
  \setlength{\tabcolsep}{7.5pt}
  \renewcommand{\arraystretch}{1.12}
  \begin{tabular}{@{}l r r r r r@{}}
    \toprule
    \textbf{Discipline} & \textbf{Tasks} & \textbf{Inst. Classes} & \textbf{Asm. Classes} & \textbf{Int. Obj.} & \textbf{Ref. Med.} \\
    \midrule
    Mechanics & 28 & 15 & 24 & 232 & 138.5 \\
    Optics & 26 & 18 & 15 & 266 & 144.5 \\
    Electromagnetism & 26 & 16 & 22 & 294 & 159.0 \\
    Thermodynamics & 15 & 18 & 9 & 116 & 192.0 \\
    Modern Physics & 15 & 18 & 11 & 148 & 208.0 \\
    \midrule
    \textbf{Total / Overall} & \textbf{110} & \textbf{38} & \textbf{78} & \textbf{1,056} & \textbf{154.5} \\
    \bottomrule
  \end{tabular}
\end{table}

\subsection{Apparatus Library}
\label{apdx:apparatus-library}

PFE distinguishes between two functional tiers of laboratory hardware: 38 general instrument classes and 78 specialized apparatus assemblies.
General instruments perform core measurement or excitation functions that transfer across physics domains, such as length scales, oscilloscopes, power supplies, voltmeters, timers, and thermometers.
In contrast, specialized apparatus assemblies recreate domain-specific experimental rigs that anchor a physical phenomenon, such as air tracks, Michelson interferometers, Wheatstone and Schering bridges, calorimeters, Millikan oil-drop chambers, and X-ray diffractometers.

\begin{figure}[htbp]
  \centering
  \includegraphics[width=\textwidth]{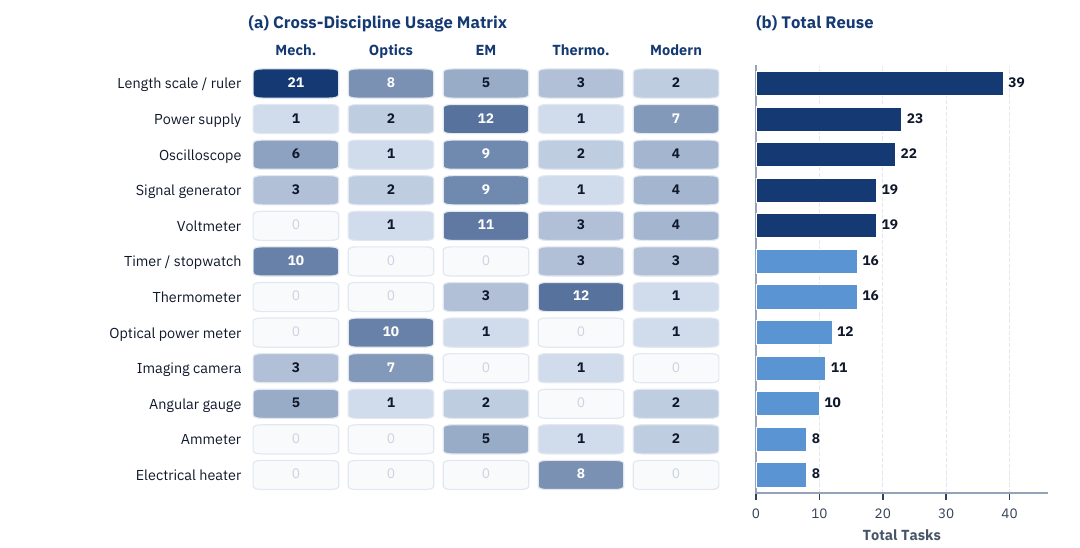}
  \caption{Cross-discipline reuse of general instrument classes in PFE. \textbf{(a)} Number of tasks using each of the twelve most frequent instrument classes across mechanics, optics, electromagnetism, thermodynamics, and modern physics. \textbf{(b)} Total task coverage across all 110 laboratories.}
  \label{fig:apdx-reuse-matrix}
\end{figure}

Table~\ref{tab:apdx-instrument-taxonomy} organizes all 38 general instrument classes into six metrological families, alongside representative apparatus assemblies across the five disciplines.
Figure~\ref{fig:apdx-reuse-matrix} further maps how the twelve most frequent general instruments transfer across disciplines.
Core measurement tools such as length scales, electrical power supplies, oscilloscopes, and signal generators span all five disciplines, whereas instruments such as electrical heaters and optical power meters concentrate in thermodynamics and optics respectively.

\begin{table}[htbp]
  \centering
  \caption{Metrological taxonomy of the 38 general instrument classes in PFE, grouped into six functional families, with task occurrence counts shown for the leading classes in each family.}
  \label{tab:apdx-instrument-taxonomy}
  \small
  \setlength{\tabcolsep}{6pt}
  \renewcommand{\arraystretch}{1.14}
  \begin{tabularx}{\linewidth}{@{}l c X@{}}
    \toprule
    \textbf{Metrological Family} & \textbf{Classes} & \textbf{Included General Instruments} \\
    \midrule
    Geometry and Mechanics & 8 & Length scale or ruler, angular gauge, screw micrometer, mass balance, contact displacement indicator, flowmeter or volumeter, force gauge, vernier caliper. \\
    Electrical Measurement & 8 & Oscilloscope or waveform recorder, voltmeter, ammeter, null galvanometer, Hall field meter, lock-in amplifier, fluxmeter, microwave RF power detector. \\
    Optical Inspection & 9 & Optical power meter or photometer, imaging camera, travelling or reading microscope, compound microscope, optical spectrometer, telescope, monochromator, Abbe refractometer, optical time-domain reflectometer. \\
    Thermal and Vacuum & 7 & Thermometer, electrical heater, controlled thermal bath, pressure gauge or barometer, laboratory oven, fluid or vacuum pump, vacuum gauge. \\
    Sources and Standards & 4 & Electrical power supply, signal generator, adjustable resistance standard, adjustable capacitance standard. \\
    Timing and Counting & 2 & Timer or stopwatch, Geiger--Muller counter. \\
    \midrule
    \textbf{Total General Instruments} & \textbf{38} & \textbf{Complemented by 78 specialized apparatus assemblies across 5 disciplines.} \\
    \bottomrule
  \end{tabularx}
\end{table}

\begin{figure}[htbp]
  \centering
  \includegraphics[width=\textwidth]{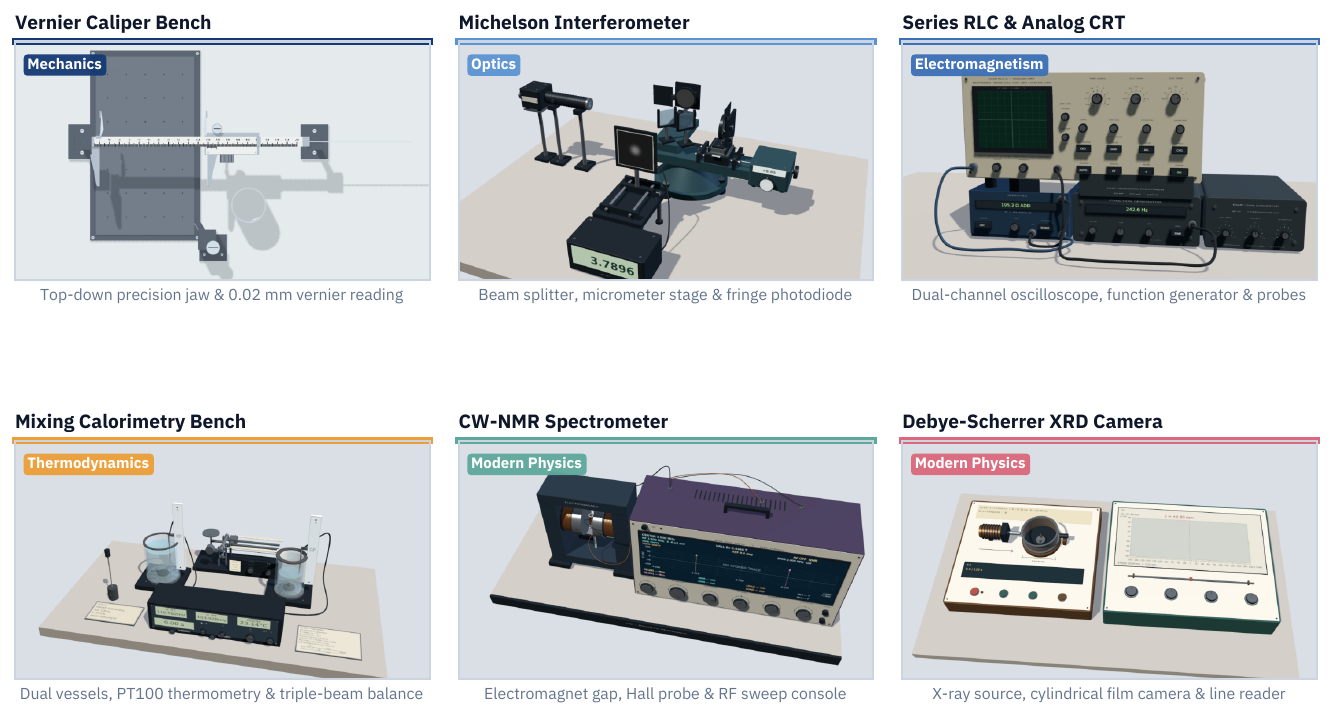}
  \caption{Representative 3D laboratory environments across the five physics disciplines in PFE, illustrating fine-grained instrument markings, optical alignment assemblies, analog waveform consoles, thermal sensors, and modern-physics spectrometers.}
  \label{fig:apdx-apparatus-gallery}
\end{figure}

Figure~\ref{fig:apdx-apparatus-gallery} displays six representative 3D laboratories spanning all five disciplines, illustrating the visual fidelity of readable analog verniers, optical benches, analog CRT oscilloscopes, calorimetry vessels, CW-NMR consoles, and Debye-Scherrer X-ray diffraction cameras.

\subsection{Task Catalog}
\label{apdx:task-catalog}

Table~\ref{tab:apdx-task-catalog} lists all 110 foundational physics experiments in PFE grouped by discipline, specifying each task identifier, measurement objective, required submission fields, interactive object count, and reference action length.

\begingroup
\scriptsize
\setlength{\tabcolsep}{4.0pt}
\renewcommand{\arraystretch}{1.10}
\begin{longtable}{@{}L{4.85cm} L{6.95cm} L{1.75cm} r r@{}}
\caption{Complete catalog of the 110 foundational physics experiments in PFE, grouped by discipline. \textbf{Fields}: submitted physical quantities; \textbf{Obj.}: interactive objects in the 3D laboratory; \textbf{Ref.}: public actions in the reference trajectory.} \label{tab:apdx-task-catalog} \\
\toprule
\textbf{Task ID} & \textbf{Measurement Objective} & \textbf{Fields} & \textbf{Obj.} & \textbf{Ref.} \\
\midrule
\endfirsthead
\toprule
\textbf{Task ID} & \textbf{Measurement Objective} & \textbf{Fields} & \textbf{Obj.} & \textbf{Ref.} \\
\midrule
\endhead
\midrule
\multicolumn{5}{r}{\textit{Continued on next page}} \\
\endfoot
\bottomrule
\endlastfoot
\rowcolor{metabg!10} \multicolumn{5}{l}{\textbf{Mechanics (28 tasks)}} \\
\texttt{airtrack-\allowbreak{}loads} & Measure the glider mass m in kg and local gravitational acceleration g in m/s$^2$ & \texttt{m, g} & 13 & 92 \\
\texttt{capillary-\allowbreak{}tension} & Measure the sample liquid's surface tension & \texttt{sigma} & 1 & 25 \\
\texttt{cart-\allowbreak{}collision-\allowbreak{}video-\allowbreak{}tracking} & Measure the coefficient of restitution of the two carts & \texttt{e} & 11 & 50 \\
\texttt{cavendish-\allowbreak{}balance} & Measure the mass of one unknown attracting sphere & \texttt{mass} & 3 & 102 \\
\texttt{coupled-\allowbreak{}pendulums} & Measure the quasistatic axial stiffness of the coupling spring at zero extension & \texttt{stiffness} & 15 & 232 \\
\texttt{doppler-\allowbreak{}sound-\allowbreak{}alternate} & Measure the sound speed of the medium & \texttt{c} & 5 & 41 \\
\texttt{driven-\allowbreak{}torsion} & Measure the resonance peak frequency (Hz) and quality factor of the driven torsion oscillator & \texttt{frequency, Q} & 7 & 130 \\
\texttt{flexural-\allowbreak{}modulus-\allowbreak{}elastic-\allowbreak{}clamp} & Measure the dynamic Young modulus of the specimen in GPa & \texttt{modulus} & 15 & 155 \\
\texttt{gyroscope-\allowbreak{}precession} & Measure the rotor moment of inertia in kg m$^2$ & \texttt{inertia} & 8 & 102 \\
\texttt{hydrostatic-\allowbreak{}density} & Measure the solid specimen and test-liquid densities at 20 degrees Celsius. Return... & \texttt{rhoSolid, rho...} & 10 & 249 \\
\texttt{incline-\allowbreak{}friction} & Measure the specimen's static and kinetic friction coefficients & \texttt{mu\_s, mu\_k} & 3 & 119 \\
\texttt{kater-\allowbreak{}pendulum} & Measure local gravitational acceleration g. Return g in m/s$^2$. & \texttt{g} & 13 & 227 \\
\texttt{magnetic-\allowbreak{}pendulum-\allowbreak{}video-\allowbreak{}field-\allowbreak{}scan} & Measure how much more the marked field increases the solid plate's amplitude decay rate than... & \texttt{decay} & 14 & 211 \\
\texttt{micrometer} & Measure the diameter of the wire, in millimeters & \texttt{D} & 5 & 32 \\
\texttt{micrometer-\allowbreak{}wire-\allowbreak{}diffraction} & Measure the diameter of the wire, in millimeters & \texttt{D} & 7 & 73 \\
\texttt{orifice-\allowbreak{}drainage} & Measure the discharge coefficient of the orifice & \texttt{coefficient} & 13 & 147 \\
\texttt{pendulum-\allowbreak{}adjustable} & Measure the gravitational acceleration on this unfamiliar planet, in m/s$^2$ & \texttt{g} & 4 & 198 \\
\texttt{pendulum-\allowbreak{}damping} & Measure the pendulum's viscous damping coefficient gamma in the plane of the angular scale & \texttt{gamma} & 8 & 244 \\
\texttt{poiseuille-\allowbreak{}flow} & Measure the liquid viscosity at 20 $^\circ$C (Pa*s) & \texttt{viscosity} & 4 & 236 \\
\texttt{ring-\allowbreak{}detachment} & Measure the liquid's surface tension & \texttt{gamma} & 7 & 164 \\
\texttt{sound-\allowbreak{}pulse-\allowbreak{}transit} & Measure the speed of sound in the unknown medium & \texttt{c} & 10 & 63 \\
\texttt{string-\allowbreak{}stiffness} & Measure the linear density and flexural rigidity of the test filament & \texttt{mu, B} & 6 & 115 \\
\texttt{torsion-\allowbreak{}wire} & Measure the shear modulus of the wire in GPa and submit \{"action":"answer","G":number\}. & \texttt{G} & 9 & 157 \\
\texttt{trifilar} & Measure specimen X's moment of inertia about its symmetry axis, in kg$\cdot$m$^2$ & \texttt{I} & 6 & 202 \\
\texttt{trifilar-\allowbreak{}offset} & Measure the mass m in kg and centroidal axial moment of inertia I in kg$\cdot$m$^2$ of either... & \texttt{m, I} & 6 & 55 \\
\texttt{vernier-\allowbreak{}150-\allowbreak{}v10} & Measure the hollow cylinder's outside diameter D, inside diameter d and length H in mm & \texttt{D, d, H} & 4 & 89 \\
\texttt{viscosity} & Measure the liquid's dynamic viscosity, in Pa$\cdot$s & \texttt{eta} & 12 & 178 \\
\texttt{young} & Measure the Young modulus of specimen X & \texttt{E} & 13 & 154 \\
\rowcolor{metabg!10} \multicolumn{5}{l}{\textbf{Optics (26 tasks)}} \\
\texttt{abbe-\allowbreak{}index} & Measure the liquid's refractive index & \texttt{n} & 6 & 152 \\
\texttt{acousto-\allowbreak{}optic-\allowbreak{}diffraction-\allowbreak{}bragg-\allowbreak{}matching} & Measure the acoustic wave speed in the crystal & \texttt{speed} & 5 & 142 \\
\texttt{air-\allowbreak{}wedge} & Measure the thickness of the unknown spacer & \texttt{thickness} & 8 & 30 \\
\texttt{concave-\allowbreak{}lens} & Measure the signed focal length of the concave lens & \texttt{f} & 28 & 52 \\
\texttt{diffraction} & Measure the slit width at the start of the experiment & \texttt{a} & 21 & 147 \\
\texttt{fabry-\allowbreak{}perot-\allowbreak{}finesse} & Measure the finesse of the Fabry--Prot cavity & \texttt{finesse} & 8 & 114 \\
\texttt{faraday-\allowbreak{}rotation-\allowbreak{}lock-\allowbreak{}in} & Measure the Verdet constant of the glass in rad/(T$\cdot$m) & \texttt{verdet} & 6 & 83 \\
\texttt{fiber-\allowbreak{}attenuation-\allowbreak{}otdr} & Measure the intrinsic fiber attenuation at 850 nm and 20 degrees Celsius, straight and... & \texttt{attenuation} & 11 & 247 \\
\texttt{fourier-\allowbreak{}spatial-\allowbreak{}filter} & Measure the spatial cutoff frequency of the installed low-pass filter along the displayed... & \texttt{fc} & 4 & 160 \\
\texttt{fresnel-\allowbreak{}biprism-\allowbreak{}conjugate-\allowbreak{}images} & Measure the wavelength of the light source & \texttt{lambda} & 6 & 231 \\
\texttt{grating-\allowbreak{}spacing} & Measure the grating period and submit \{d\} in micrometres. & \texttt{d} & 18 & 139 \\
\texttt{lens-\allowbreak{}autocollimation} & Measure the focal length f of the converging lens, in millimeters & \texttt{f} & 15 & 198 \\
\texttt{liquid-\allowbreak{}crystal-\allowbreak{}eo} & For parallel polarizer and analyzer axes, measure the cell RMS voltages at 10\% and 90\% of... & \texttt{v10, v90} & 6 & 214 \\
\texttt{michelson-\allowbreak{}doublet} & Measure the wavelength separation of the source's two spectral lines in nm & \texttt{delta} & 13 & 206 \\
\texttt{microscope-\allowbreak{}magnification} & Measure the absolute angular magnification of the microscope relative to viewing from 250 mm & \texttt{M} & 7 & 87 \\
\texttt{modulated-\allowbreak{}light-\allowbreak{}speed-\allowbreak{}delay-\allowbreak{}substitution} & Measure the speed of modulated light in an unknown medium (m/s) & \texttt{speed} & 4 & 99 \\
\texttt{monochromator-\allowbreak{}calibration} & Measure the unknown emission wavelength in nm & \texttt{lambda} & 5 & 247 \\
\texttt{newtonrings} & Measure the lens radius of curvature in meters & \texttt{R} & 10 & 41 \\
\texttt{newtonrings-\allowbreak{}liquid} & Measure the liquid refractive index and submit \{"action":"answer","n":number\}. & \texttt{n} & 13 & 102 \\
\texttt{polarization} & Measure the relative transmission-axis offset theta0 of the two polarizer mounts (degrees... & \texttt{theta0, r} & 24 & 154 \\
\texttt{stokes} & Measure the normalized Stokes parameters s1, s2 and s3 in the transverse basis (+Y, -Z),... & \texttt{s1, s2, s3} & 8 & 53 \\
\texttt{stokes-\allowbreak{}rotating-\allowbreak{}retarder} & Measure the normalized Stokes parameters s1, s2 and s3 in the transverse basis (+Y, -Z),... & \texttt{s1, s2, s3} & 7 & 70 \\
\texttt{sugar-\allowbreak{}polarimetry} & Measure the total sugar mass concentration at 20.0 C & \texttt{concentration} & 13 & 245 \\
\texttt{telescope-\allowbreak{}magnification-\allowbreak{}pupil-\allowbreak{}ratio} & Measure the magnitude of the telescope angular magnification & \texttt{M} & 7 & 188 \\
\texttt{waveplate-\allowbreak{}senarmont} & Measure the normal-incidence retardance of plate X at the source wavelength & \texttt{delta} & 8 & 81 \\
\texttt{young-\allowbreak{}double-\allowbreak{}slit} & Measure the double-slit spacing (mm) & \texttt{spacing} & 5 & 172 \\
\rowcolor{metabg!10} \multicolumn{5}{l}{\textbf{Electromagnetism (26 tasks)}} \\
\texttt{ac-\allowbreak{}inductance-\allowbreak{}hay-\allowbreak{}bridge} & Measure the coil's intrinsic winding inductance and DC winding resistance at 20.0 C in free... & \texttt{L, R} & 11 & 247 \\
\texttt{bridge} & Measure the resistance of the unknown resistor, in ohms & \texttt{R} & 10 & 147 \\
\texttt{bridge-\allowbreak{}rectifier} & Measure the DC output voltage and peak-to-peak output ripple of the filtered bridge at its... & \texttt{dc, ripple} & 14 & 35 \\
\texttt{dielectric-\allowbreak{}relaxation-\allowbreak{}time-\allowbreak{}domain-\allowbreak{}reflection} & Measure the sample's dielectric relaxation time & \texttt{tau} & 7 & 248 \\
\texttt{diode-\allowbreak{}iv} & Measure the diode junction ideality factor and dark reverse saturation current at 298.15 K & \texttt{eta, Is} & 8 & 248 \\
\texttt{ferroelectric-\allowbreak{}loop} & Measure remanent polarization in C/cm$^2$ and coercive field in kV/cm & \texttt{Pr, Ec} & 12 & 202 \\
\texttt{field-\allowbreak{}differential-\allowbreak{}probe} & Measure the electric-field components at P under the voltage marked beside P & \texttt{Ex, Ey} & 11 & 103 \\
\texttt{geomagnetic-\allowbreak{}horizontal-\allowbreak{}needle-\allowbreak{}period} & Measure the local horizontal magnetic-field magnitude & \texttt{field} & 17 & 247 \\
\texttt{gmr-\allowbreak{}ratio} & Measure the maximum giant magnetoresistance ratio (relative to the parallel-state... & \texttt{MR, Bs} & 3 & 56 \\
\texttt{hall} & Measure the magnetic-field magnitude B at P under the marked excitation condition and the... & \texttt{B, n} & 11 & 170 \\
\texttt{hysteresis-\allowbreak{}ballistic-\allowbreak{}dc} & Measure the sample's quasi-static major-loop remanence Br and coercive field Hc & \texttt{Br, Hc} & 17 & 227 \\
\texttt{induction-\allowbreak{}flux} & Measure the signed per-turn magnetic flux change \_B-\_A along the marked positive coil normal & \texttt{fluxChange} & 10 & 237 \\
\texttt{kelvin-\allowbreak{}resistance} & Measure the specimen resistance and the combined series resistance of the two force leads at... & \texttt{R, R\_leads} & 8 & 224 \\
\texttt{loaded-\allowbreak{}slidewire} & Measure the end-to-end resistance of the slide wire in ohms & \texttt{resistance} & 2 & 25 \\
\texttt{meter-\allowbreak{}conversion-\allowbreak{}half-\allowbreak{}deflection} & Measure the movement's coil resistance and full-scale current, then configure the meter for... & \texttt{Rg, Ig, Rx} & 7 & 101 \\
\texttt{microwave-\allowbreak{}bragg} & Measure the plane spacing of the periodic specimen & \texttt{d} & 11 & 246 \\
\texttt{mutual-\allowbreak{}inductance} & Measure the mutual inductance at the two stops A and B in mH & \texttt{A, B} & 9 & 35 \\
\texttt{oscilloscope-\allowbreak{}xy} & Measure the frequencies of the three output settings on source A & \texttt{f1, f2, f3} & 24 & 105 \\
\texttt{pn-\allowbreak{}temperature-\allowbreak{}coefficient} & Measure the diode forward-voltage temperature coefficient at the marked current and... & \texttt{coefficient} & 6 & 134 \\
\texttt{potentiometer} & Measure the electromotive force of the unknown cell, in volts & \texttt{E} & 9 & 164 \\
\texttt{rc-\allowbreak{}transient-\allowbreak{}constant-\allowbreak{}current} & Measure the sample capacitor's zero-bias differential capacitance C & \texttt{C} & 13 & 240 \\
\texttt{rlc-\allowbreak{}analog} & Measure the unknown coil's inductance L (H) and series resistance R (ohms) & \texttt{L, R} & 29 & 120 \\
\texttt{rlc-\allowbreak{}capacitor} & Measure the capacitance C (F) and equivalent series resistance ESR (ohms) of capacitor module X & \texttt{C, ESR} & 28 & 235 \\
\texttt{schering-\allowbreak{}bridge} & Measure capacitance in nF and loss tangent for the unknown capacitor & \texttt{capacitance, ...} & 7 & 154 \\
\texttt{silicon-\allowbreak{}photovoltaic} & Measure the maximum load power and corresponding load resistance of the silicon cell at the... & \texttt{power, load} & 3 & 79 \\
\texttt{thermistor-\allowbreak{}beta} & Measure the thermistor beta and its resistance at 25 $^\circ$C & \texttt{beta, R25} & 7 & 64 \\
\rowcolor{metabg!10} \multicolumn{5}{l}{\textbf{Thermodynamics (15 tasks)}} \\
\texttt{brownian-\allowbreak{}diffusion} & Measure the diffusion coefficient & \texttt{diffusion} & 10 & 204 \\
\texttt{calorimetry} & Measure the specific heat capacity of specimen X, in J/(kg K) & \texttt{c} & 9 & 243 \\
\texttt{calorimetry-\allowbreak{}electrical-\allowbreak{}heating} & Measure the specific heat capacity of specimen X, in J/(kg K) & \texttt{c} & 7 & 190 \\
\texttt{conductivity-\allowbreak{}digital} & Measure the thermal conductivity of sample X & \texttt{k} & 6 & 102 \\
\texttt{cooling-\allowbreak{}specific-\allowbreak{}heat} & Measure the specific heat capacity of the unknown metal sample & \texttt{c} & 1 & 25 \\
\texttt{curie-\allowbreak{}thermomagnetism} & Measure the specimen's Curie temperature & \texttt{temperature} & 13 & 248 \\
\texttt{gas-\allowbreak{}adiabatic-\allowbreak{}ruchardt} & Measure the sample gas heat-capacity ratio Cp/Cv at 293.15 K. Return... & \texttt{gamma} & 11 & 249 \\
\texttt{greybody-\allowbreak{}emissivity-\allowbreak{}band-\allowbreak{}reflectometer} & Measure the greybody sample's effective emissivity & \texttt{emissivity} & 11 & 249 \\
\texttt{heat-\allowbreak{}engine-\allowbreak{}pv} & Measure the net work done by the gas per quasi-static Stirling cycle between 55 and 90 mL... & \texttt{W} & 14 & 249 \\
\texttt{phase-\allowbreak{}change-\allowbreak{}round} & Measure the melting temperature and specific latent heat of fusion of specimen X & \texttt{Tm, L} & 8 & 95 \\
\texttt{refrigerator-\allowbreak{}cop} & Measure the refrigerator coefficient of performance at the marked reference condition, with... & \texttt{cop} & 8 & 192 \\
\texttt{thermal-\allowbreak{}expansion} & Measure the specimen's linear thermal expansion coefficient & \texttt{alpha} & 3 & 36 \\
\texttt{thermal-\allowbreak{}expansion-\allowbreak{}optical-\allowbreak{}lever} & Measure the specimen's linear thermal expansion coefficient at the reference temperature... & \texttt{alpha} & 5 & 208 \\
\texttt{thermocouple} & Measure the temperature of bath X & \texttt{T} & 4 & 162 \\
\texttt{thermocouple-\allowbreak{}step} & Measure the thermocouple's 50\% and 90\% voltage step-response times & \texttt{t50, t90} & 6 & 172 \\
\rowcolor{metabg!10} \multicolumn{5}{l}{\textbf{Modern Physics (15 tasks)}} \\
\texttt{cw-\allowbreak{}nmr} & Measure the sample's gyromagnetic-ratio magnitude & \texttt{gamma} & 7 & 249 \\
\texttt{cw-\allowbreak{}nmr-\allowbreak{}alternate} & Measure the magnitude of the sample gyromagnetic ratio in frequency units & \texttt{gamma} & 9 & 249 \\
\texttt{cw-\allowbreak{}nmr-\allowbreak{}field-\allowbreak{}sweep} & Measure the magnitude of the sample gyromagnetic ratio in frequency units & \texttt{gamma} & 9 & 208 \\
\texttt{electron-\allowbreak{}diffraction} & Measure the two crystal plane spacings & \texttt{d1, d2} & 3 & 39 \\
\texttt{franckhertz} & Measure the first excitation energy of gas X in eV & \texttt{E} & 13 & 244 \\
\texttt{geiger-\allowbreak{}dead-\allowbreak{}time} & Measure the detector's non-extending dead time at 950 V. Report deadTime in microseconds (s). & \texttt{deadTime} & 19 & 142 \\
\texttt{halflife} & Measure the half-life of the source, in seconds & \texttt{T\_half} & 11 & 92 \\
\texttt{hydrogen-\allowbreak{}deuterium} & Measure the deuterium-to-hydrogen integrated intensity ratio for the indicated Balmer line & \texttt{ratio} & 9 & 243 \\
\texttt{oildrop} & Measure the elementary charge in this simulated environment, in coulombs & \texttt{e} & 11 & 239 \\
\texttt{photoelectric} & In this simulated environment, measure the effective Planck constant h (J*s) and the... & \texttt{h, phi} & 14 & 242 \\
\texttt{powder-\allowbreak{}xrd} & Measure the lattice constant of the unknown cubic crystal & \texttt{lattice} & 8 & 155 \\
\texttt{powder-\allowbreak{}xrd-\allowbreak{}debye-\allowbreak{}film} & Measure the lattice constant of the unknown cubic crystal & \texttt{lattice} & 8 & 74 \\
\texttt{rutherford-\allowbreak{}scattering} & Measure the differential alpha-scattering cross section at the marked angle & \texttt{crossSection} & 6 & 68 \\
\texttt{vacuum-\allowbreak{}pumping-\allowbreak{}speed-\allowbreak{}steady-\allowbreak{}throughput} & Measure the unrestricted chamber-port effective pumping speed, including the connecting... & \texttt{speed} & 8 & 241 \\
\texttt{zeemanem-\allowbreak{}scanning-\allowbreak{}etalon} & Measure the electron charge-to-mass ratio in this simulated environment & \texttt{em} & 13 & 96 \\
\end{longtable}
\endgroup

\clearpage
\section{Capability Taxonomy}
\label{apdx:capability-taxonomy}

\begin{figure}[htbp]
  \centering
  \includegraphics[width=\textwidth]{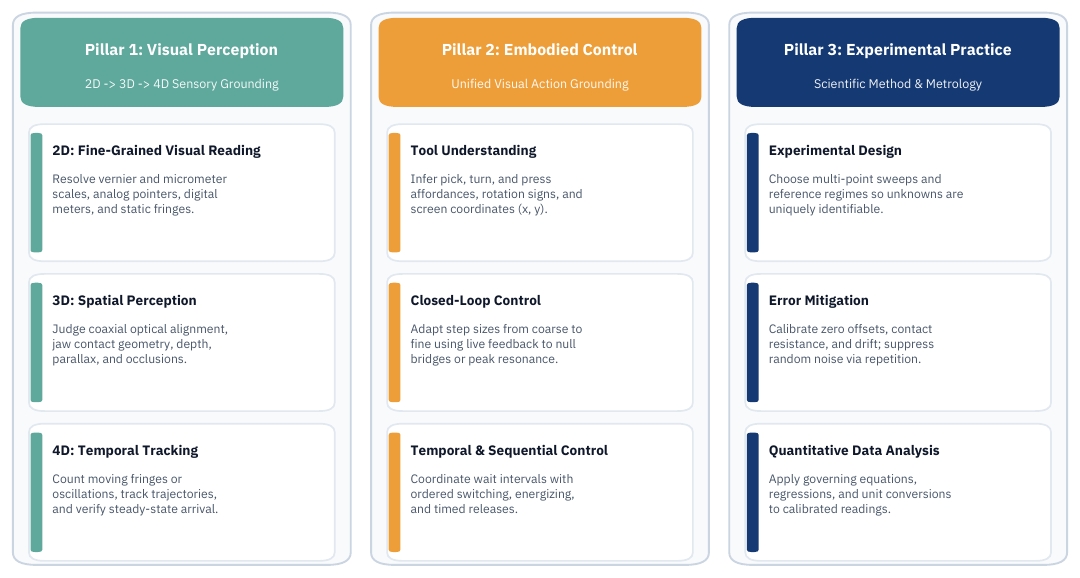}
  \caption{Fine-grained capability taxonomy evaluated by PFE across three pillars: Visual Perception spanning 2D, 3D, and 4D sensory grounding, Embodied Control across three manipulation modes, and Experimental Practice across design, error mitigation, and quantitative analysis.}
  \label{fig:apdx-capability-taxonomy}
\end{figure}

Completing a physics experiment in PFE requires integrating perceptual, physical, and methodological skills across long closed loops.
To clarify the exact capabilities examined by the benchmark beyond coarse pass rates, we decompose our three evaluation pillars into nine fine-grained competencies, illustrated in Figure~\ref{fig:apdx-capability-taxonomy}.

\subsection{Visual Perception}
\label{apdx:cap-visual}

\begin{figure}[htbp]
  \centering
  \includegraphics[width=\textwidth]{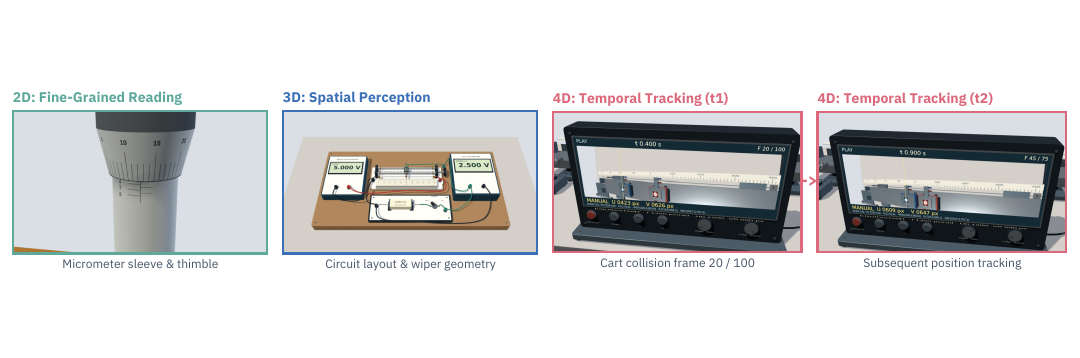}
  \caption{Representative visual perception demands across dimensionalities in PFE. \textbf{2D}: reading composite sleeve and thimble graduations on a screw micrometer in \texttt{flexural-modulus-elastic-clamp}. \textbf{3D}: interpreting benchtop circuit wiring, wiper geometry, and spatial layout in \texttt{loaded-slidewire}. \textbf{4D}: tracking an oil droplet's uniform terminal descent across calibrated eyepiece reticle lines ($0.1\,\text{mm/div}$) over sequential \texttt{wait(2s)} steps in \texttt{oildrop}.}
  \label{fig:apdx-visual-spectrum}
\end{figure}

Because all observations are restricted to rendered RGB camera frames, PFE evaluates visual perception across three progressive dimensionalities.
Figure~\ref{fig:apdx-visual-spectrum} illustrates representative laboratory frames spanning 2D reading, 3D spatial reasoning, and 4D temporal tracking.

\textbf{Fine-grained visual reading in 2D.}
Agents must resolve high-precision instrument markings from static camera frames, including vernier and micrometer scales, nonlinear analog dial pointers, digital multimeter digits, oscilloscope grids, and optical diffraction or interference patterns.
Small visual misreadings frequently propagate nonlinearly into final physical estimates.

\textbf{Spatial perception in 3D.}
Operating a 3D benchtop laboratory demands geometric reasoning beyond flat image reading.
Agents must judge coaxial optical alignment, verify whether caliper jaws or micrometer anvils physically contact a specimen, recognize viewing-angle parallax, and locate partially occluded knobs or switches across camera viewpoints.

\textbf{Temporal tracking in 4D.}
Many physical measurements require perceiving how visual states evolve over time across sequential frames.
Agents must track moving carts or falling oil droplets, count passing interference fringes or pendulum oscillations, identify dynamic resonance peaks, and judge whether thermal or electrical transients have settled into steady state.

\subsection{Embodied Control}
\label{apdx:cap-control}

Operating physical instruments through normalized image coordinates requires three distinct control capabilities.

\textbf{Tool understanding.}
Agents must infer control affordances from raw visual appearance: identifying which components accept \texttt{pick}, \texttt{turn}, \texttt{press}, \texttt{move}, or \texttt{rotate}, understanding rotation polarity and mechanical limits, and accurately localizing interactive controls at normalized screen coordinates $(x, y)$.
Determining these affordances systematically before committing to parameter sweeps mirrors recent findings on autonomous exploration prior to exploitation in unfamiliar environments~\citep{Ye2026LookBeforeYouLeap}.

\textbf{Closed-loop control.}
Numerous laboratory tasks require iterative, feedback-driven adjustment rather than one-shot actuation.
Agents must adapt step sizes from coarse to fine based on live visual feedback to balance an electrical bridge, bring optical fringes into focus, or sweep a drive frequency onto a resonant standing-wave peak without overshooting or entering non-convergent loops.

\textbf{Temporal and sequential control.}
Physical experiments impose strict causal and temporal dependencies across actions.
Agents must sequence multi-step state transitions correctly, such as energizing power supplies before reading circuits, switching spectral filters or load resistors in order, coordinating explicit \texttt{wait} durations for thermal equilibration, and timing dynamical releases.

\begin{figure}[htbp]
  \centering
  \includegraphics[width=\textwidth]{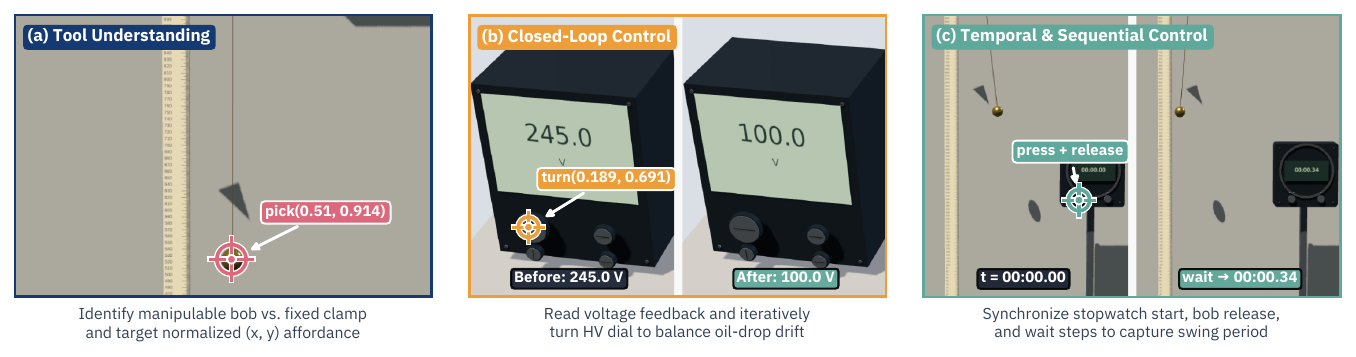}
  \caption{Representative embodied control demands in PFE. \textbf{(a) Tool understanding}: localizing the manipulable brass bob at normalized coordinates $(0.51, 0.914)$ rather than fixed frame mounts in \texttt{pendulum-adjustable}. \textbf{(b) Closed-loop control}: adjusting the high-voltage supply from $245.0\,\text{V}$ to $100.0\,\text{V}$ via \texttt{turn(0.189, 0.691)} in \texttt{oildrop}. \textbf{(c) Temporal and sequential control}: coordinating stopwatch actuation, bob release, and timed \texttt{wait} steps to capture oscillation dynamics.}
  \label{fig:apdx-control-spectrum}
\end{figure}

Figure~\ref{fig:apdx-control-spectrum} illustrates all three embodied control competencies directly on live RGB laboratory observations, pairing normalized screen coordinates $(x, y)$ with observed state transitions.

\subsection{Experimental Practice}
\label{apdx:cap-practice}

Even with accurate perception and reliable control, solving a laboratory task requires sound scientific methodology across three dimensions.

\textbf{Experimental design.}
Agents must select independent operating conditions, parameter sweeps, and reference regimes that provide sufficient unconfounded evidence to determine every unknown quantity.
Transferring such experimental strategies across distinct laboratory setups also aligns with cross-task skill evolution in agentic reinforcement learning~\citep{Yao2026SkillRise}.

\textbf{Error mitigation.}
Agents must recognize and remove both systematic biases, such as closed-jaw zero offsets, wiper contact resistance, voltmeter bias, and background drift, and random fluctuations through repeated trials and averaging.

\textbf{Quantitative data analysis.}
Finally, agents must transform calibrated observations into physical estimates using correct governing equations, regressions, and unit conversions.

\clearpage
\section{Environment Interface and Verification}
\label{apdx:interface-prompts}

\subsection{Sandbox Protocol}
\label{apdx:mcp-interface}

Each laboratory runs inside an isolated 3D sandbox exposed through a Model Context Protocol bridge that organizes the 11 generic tools from Section~\ref{sec:pfe-execution} into three wire endpoints: \texttt{observe}, \texttt{act}, and \texttt{calculate}.
Specifically, \texttt{observe} returns the current $1280\times720$ rendered RGB frame; \texttt{act} dispatches any of the ten laboratory action primitives, advances the coupled physics backend, and returns the newly rendered RGB frame together with minimal step status; and \texttt{calculate} evaluates client-side arithmetic, scientific functions, and column reductions over supplied readings without querying hidden simulator state.
Between turns, the simulation clock remains frozen so that model inference latency never distorts time-dependent physical measurements.

To prevent agents from bypassing visual experimentation through shell commands or filesystem inspection, both Codex and Claude Code run with strict MCP isolation and native host tools disabled.
Every interaction passes through the three MCP endpoints using structured JSON payloads:
\begin{promptbox}{Structured MCP Tool Invocation Examples}
\texttt{observe(\{\})} $\;\to\;$ returns current $1280\times 720$ rendered RGB frame.\\
\texttt{act(\{"action":"turn","x":0.189,"y":0.691,"turns":-2.5\})} $\;\to\;$ returns updated RGB frame.\\
\texttt{calculate(\{"expr":"4*pi\^{}2*L/T\^{}2","vars":\{"L":0.512,"T":1.142\}\})} $\;\to\;$ \texttt{\{"value":15.501\}}.
\end{promptbox}

\subsection{Action Primitives}
\label{apdx:action-mechanics}

The \texttt{act} endpoint exposes ten unified public actions across all 110 laboratories, summarized with their exact schema parameter ranges in Table~\ref{tab:apdx-action-interface}.
All spatial selection and actuation primitives operate strictly in normalized image coordinates $(x, y) \in [0, 1]^2$ on the current RGB observation.
Changing the camera viewpoint therefore updates where every object must be targeted visually, ensuring that no persistent named device handles are exposed.

\begin{table}[htbp]
  \centering
  \caption{Detailed specification of the ten public action primitives exposed through \texttt{act} and the client-side \texttt{calculate} utility across all 110 PFE laboratories.}
  \label{tab:apdx-action-interface}
  \footnotesize
  \setlength{\tabcolsep}{5.0pt}
  \renewcommand{\arraystretch}{1.16}
  \begin{tabularx}{\linewidth}{@{}l l l X@{}}
    \toprule
    \textbf{Category} & \textbf{Primitive} & \textbf{Parameter Domain} & \textbf{Underlying Mechanism and Physical Behavior} \\
    \midrule
    Viewpoint & \texttt{look} & $\text{horiz}, \text{vert} \in [-180, 180]^\circ$, $\text{zoom} \in [0.1, 10]$, $\text{focus}_{x,y} \in [0, 1]$ & Orbits, pans, or zooms the active 3D camera to inspect fine graduations or resolve visual occlusions, updating subsequent screen coordinates. \\
    & \texttt{front} & None & Resets the active camera to the default benchtop overview pose. \\
    \midrule
    Object & \texttt{pick} & $x, y \in [0, 1]$ & Casts a ray through the normalized screen pixel into the 3D scene to grasp a movable specimen, weight, or optical component. \\
    & \texttt{move} & $\text{right}, \text{down}, \text{lift} \in [-250, 250]\,\text{mm}$, $\text{frame} \in \{\text{world}, \text{camera}\}$ & Translates a held component across the workspace subject to collision and mounting constraints. \\
    & \texttt{rotate} & $\text{pitch}, \text{yaw}, \text{roll} \in [-180, 180]^\circ$ & Reorients a held or rotatable apparatus element around its permitted mechanical degrees of freedom. \\
    & \texttt{release} & None & Releases the currently held object onto the bench, mount, or measurement cradle. \\
    \midrule
    Control & \texttt{turn} & $x, y \in [0, 1]$, $\text{turns} \in [-20, 20]$ & Raycasts onto rotary knobs, micrometer thimbles, or vernier sliders and applies continuous clockwise or counterclockwise rotation bounded by mechanical stops. \\
    & \texttt{press} & $x, y \in [0, 1]$ & Actuates discrete switches, circuit breakers, push-buttons, or instrument mode selectors under the target pixel. \\
    \midrule
    Execution & \texttt{wait} & $\text{duration} \in [0, 2]\,\text{s}$ & Advances the code-driven physics engine to observe oscillations, cooling, droplet drift, or steady-state settling. \\
    & \texttt{calculate} & Expression + up to 256 values & Evaluates client-side arithmetic, powers, scientific functions, and column reductions without accessing simulator state. \\
    & \texttt{answer} & Task JSON schema & Submits final physical quantity estimates to the external verifier and terminates the episode. \\
    \bottomrule
  \end{tabularx}
\end{table}

\begin{figure}[htbp]
  \centering
  \includegraphics[width=\textwidth]{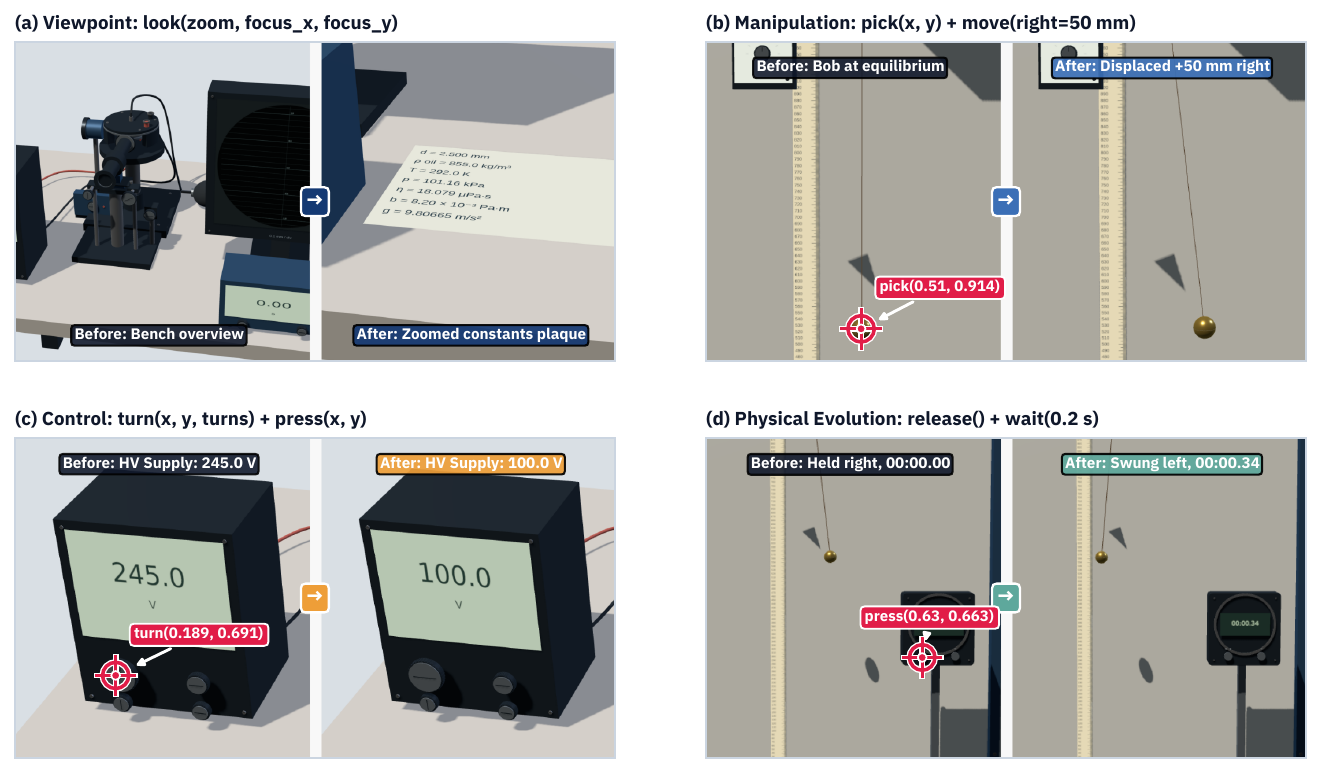}
  \caption{Before-and-after visual demonstrations of PFE's public action primitives. \textbf{(a)} \texttt{look} zooms from the \texttt{oildrop} bench overview onto the physical constants plaque. \textbf{(b)} \texttt{pick(0.51, 0.914)} and \texttt{move(right=50 mm)} displace the pendulum bob from equilibrium. \textbf{(c)} \texttt{turn(0.189, 0.691)} lowers the high-voltage supply from $245.0\,\text{V}$ to $100.0\,\text{V}$. \textbf{(d)} \texttt{press(0.63, 0.663)}, \texttt{release}, and \texttt{wait(0.2 s)} initiate oscillation and advance the stopwatch to $00{:}00.34$.}
  \label{fig:apdx-action-demos}
\end{figure}

Figure~\ref{fig:apdx-action-demos} provides before-and-after visual demonstrations of the four action families on live 3D laboratories, marking the exact normalized screen coordinates targeted by the agent.

\subsection{Error Models and Verification}
\label{apdx:error-verification}

Each laboratory runs on a fixed random seed so that initial apparatus states and pseudorandom measurement streams are reproducible while preserving physical uncertainty during experimentation.
Following standard metrology conventions~\citep{JCGM200,Taylor1997}, our code-driven physics backends model two error families: systematic errors such as closed-jaw zero offsets, wiper contact resistance, voltmeter offsets, optical parallax, and thermal drift, alongside random errors such as timing jitter, reading noise, and Brownian droplet fluctuations.
In selected laboratories measuring standard physical constants, we alter the underlying parameter in code and inform the agent in the task prompt so that target values cannot be recalled from textbook memory.
An external outcome-based verifier then checks whether every submitted estimate $\hat{y}_k$ lies within its task-specific tolerance $\tau_k$ around the ground truth $y_k$.

Table~\ref{tab:apdx-error-tolerances} summarizes representative systematic and random error sources, altered-constant sampling ranges, and external verifier acceptance tolerances $\tau_k$ across the five physics disciplines.

\begin{table}[htbp]
  \centering
  \caption{Representative systematic and random error models, altered-constant sampling ranges, and external verifier tolerances across the five physics disciplines in PFE.}
  \label{tab:apdx-error-tolerances}
  \footnotesize
  \setlength{\tabcolsep}{5.0pt}
  \renewcommand{\arraystretch}{1.16}
  \begin{tabularx}{\linewidth}{@{}l X X l@{}}
    \toprule
    \textbf{Discipline} & \textbf{Modeled Systematic and Random Errors} & \textbf{Altered Constants / Ranges} & \textbf{Representative Tolerances $\tau_k$} \\
    \midrule
    Mechanics & Closed-jaw zero offset up to $0.5\,\text{mm}$, viscous damping $\gamma \in [0.065, 0.17]\,\text{s}^{-1}$, timing and reading jitter & Gravity $g \in [3, 23]\,\text{m/s}^2$, string length $L \in [400, 800]\,\text{mm}$ & $\max(0.02\,\text{mm},\,\text{res.})$ for vernier; $2\%\text{--}3\%$ for dynamical moduli \\
    Optics & Optical background irradiance, viewing-angle parallax, finite analyzer extinction ratio & Polarizer offset $\theta_0 \in [0^\circ, 180^\circ)$, custom spectral doublets & $1\%$ wavelength; $3\%$ doublet $\Delta\lambda$; $4\%$ spectral linewidth \\
    Electromagnetism & Wiper contact resistance, finite meter impedance, parasitic series resistance and ESR & Custom unknown $L$, $C$, $R$, and coil parameters & $2.5\%$ for $L$ or $C$; $\max(1\,\Omega,\,5\%\text{--}6\%)$ for series $R$ / ESR \\
    Thermodynamics & Voltage offset $\in [-0.15, 0.15]\,\text{mV}$, natural versus forced convection drift, sensor noise & Unknown alloy heat capacity and step-response time constants & $\max(10\,\text{J/(kg}\cdot\text{K)},\,3\%)$ for $c$; $\max(0.12\,\text{s},\,5\%)$ for $t_{50}$ \\
    Modern Physics & Voltmeter zero offset, dark current, Brownian droplet fluctuations, counting variance & Charge $e \in [1.4, 3.2]\times 10^{-19}\,\text{C}$; Planck $h \in [5.4, 8.0]\times 10^{-34}\,\text{J}\cdot\text{s}$ & $3\%$ relative for $e$ and $h$; $0.06\,\text{eV}$ absolute for work function $\phi$ \\
    \bottomrule
  \end{tabularx}
\end{table}

\subsection{Task Prompts}
\label{apdx:prompts}

Each task instruction specifies only the measurement objective, required submission format, shared interface instructions, and episode budget cap without procedural steps.
Both Codex and Claude Code receive this task prompt directly without a separate hidden system prompt, with native shell and file tools disabled via strict MCP configuration.

\begin{promptbox}{Shared Interface Instruction and Episode Budget Notice}
Use observe for an image, act for one action, and calculate for arithmetic. Actions: look, front, pick, move, rotate, release, turn, press, wait, answer. Image coordinates range from 0 to 1. You have a total budget of 500 tool calls for this task; submit your answer via act(action="answer", ...) before the budget runs out.
\end{promptbox}

\begin{promptbox}{Mechanics: Vernier Caliper (\texttt{vernier-150-v10})}
Measure the hollow cylinder's outside diameter D, inside diameter d and length H in mm. Submit D, d, H.

\medskip
\noindent Use observe for an image, act for one action, and calculate for arithmetic. Actions: look, front, pick, move, rotate, release, turn, press, wait, answer. Image coordinates range from 0 to 1.
\end{promptbox}

\begin{promptbox}{Optics: Malus Polarization (\texttt{polarization})}
Measure the relative transmission-axis offset theta0 of the two polarizer mounts (degrees modulo 180) and the analyzer extinction ratio r (dimensionless). Submit \{"action":"answer","theta0":number,"r":number\}.

\medskip
\noindent Use observe for an image, act for one action, and calculate for arithmetic. Actions: look, front, pick, move, rotate, release, turn, press, wait, answer. Image coordinates range from 0 to 1.
\end{promptbox}

\begin{promptbox}{Electromagnetism: Analog RLC Circuit (\texttt{rlc-analog})}
Measure the unknown coil's inductance L (H) and series resistance R (ohms); submit \{L,R\}.

\medskip
\noindent Use observe for an image, act for one action, and calculate for arithmetic. Actions: look, front, pick, move, rotate, release, turn, press, wait, answer. Image coordinates range from 0 to 1.
\end{promptbox}

\begin{promptbox}{Thermodynamics: Thermocouple Step Response (\texttt{thermocouple-step})}
Measure the thermocouple's 50\% and 90\% voltage step-response times. Submit \{"action":"answer","t50":number,"t90":number\}, both in seconds.

\medskip
\noindent Use observe for an image, act for one action, and calculate for arithmetic. Actions: look, front, pick, move, rotate, release, turn, press, wait, answer. Image coordinates range from 0 to 1.
\end{promptbox}

\begin{promptbox}{Modern Physics: Altered Elementary Charge (\texttt{oildrop})}
Measure the elementary charge in this simulated environment, in coulombs. Submit \{"action":"answer","e":number\}.

\medskip
\noindent Use observe for an image, act for one action, and calculate for arithmetic. Actions: look, front, pick, move, rotate, release, turn, press, wait, answer. Image coordinates range from 0 to 1.
\end{promptbox}

\clearpage
\section{Extended Results and Diagnostics}
\label{apdx:extended-results}

This section expands upon the main evaluation with discipline-level difficulty profiles, task-level model complementarity, cross-harness overlap, and trajectory budget dynamics.

\subsection{Difficulty Profile}
\label{apdx:discipline-difficulty}

Combining the benchmark composition in Table~\ref{tab:apdx-discipline-summary} with the main-text pass rates reveals distinct bottlenecks across disciplines.
Mechanics exhibits the lowest pass rate for the top two models despite having the shortest median golden action length of 138.5 actions, reflecting stringent sub-millimeter visual reading and mechanical contact constraints.
Conversely, thermodynamics and modern physics require the longest reference trajectories, with medians of 192.0 and 208.0 actions respectively, where open-weight models frequently drop to 0\% or 6.7\% due to prolonged calibration and waiting sequences.

\begin{figure}[htbp]
  \centering
  \includegraphics[width=\textwidth]{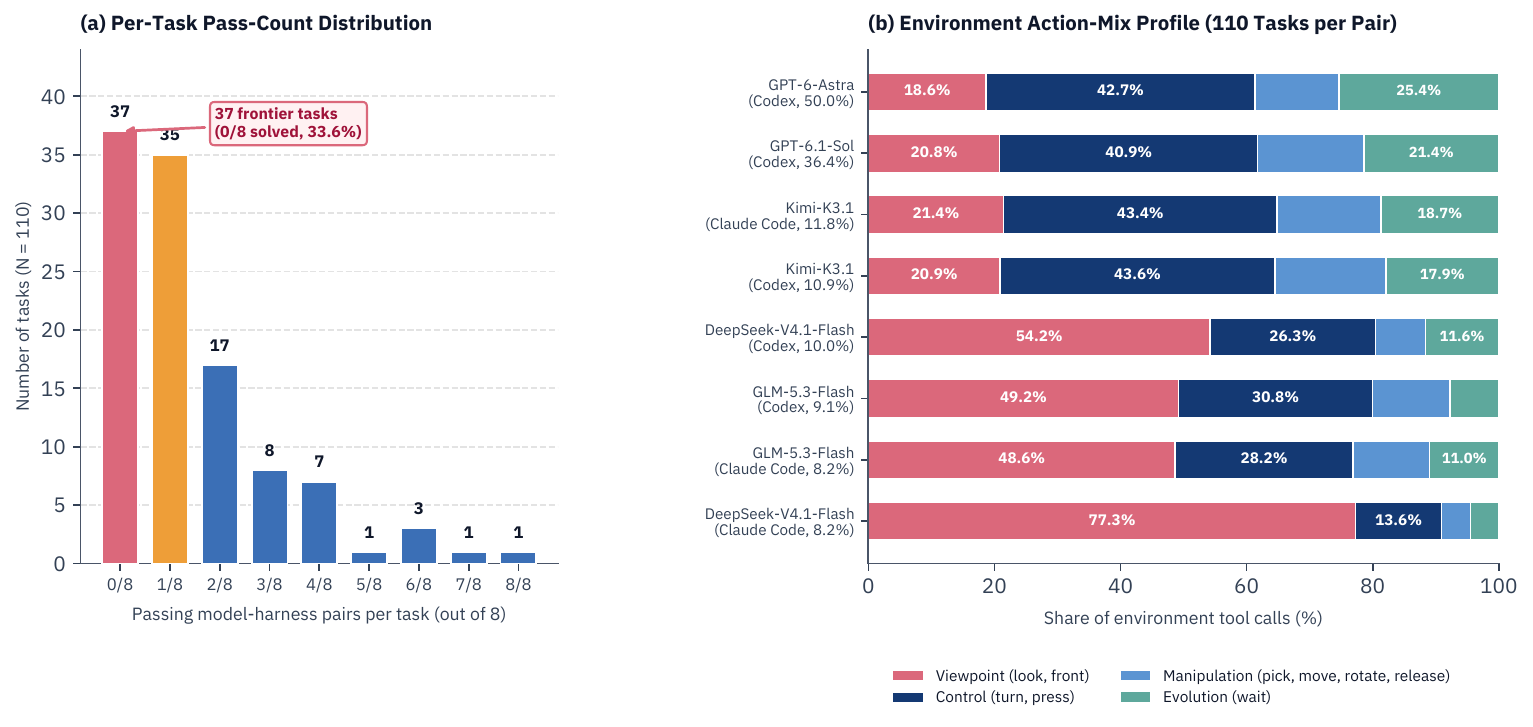}
  \caption{Per-task difficulty distribution and behavioral action telemetry across all 110 tasks. \textbf{(a)} Number of passing runs per task across the eight model--harness pairs, highlighting the 37 frontier tasks solved by none. \textbf{(b)} Share of environment actions spent on viewpoint navigation, instrument control, object manipulation, and physical time evolution.}
  \label{fig:apdx-difficulty-telemetry}
\end{figure}

Figure~\ref{fig:apdx-difficulty-telemetry}(a) plots the per-task pass-count distribution across all 110 experiments over the eight evaluated model--harness pairs.
The difficulty spectrum is strongly right-skewed: only one task is solved by all eight pairs, 35 tasks are solved by exactly one pair, and 37 frontier tasks remain unsolved by every evaluated model, spanning 13 mechanics, 9 electromagnetism, 7 thermodynamics, 5 optics, and 3 modern physics laboratories.
These zero-pass experiments combine tight metrological tolerances with multi-stage error cancellation, such as high-precision vernier or micrometer readings under thermal and mechanical offsets, coupled bridge balancing, and multi-parameter nonlinear regressions.

\subsection{Model Agreement}
\label{apdx:model-agreement}

\begin{figure}[htbp]
  \centering
  \includegraphics[width=\textwidth]{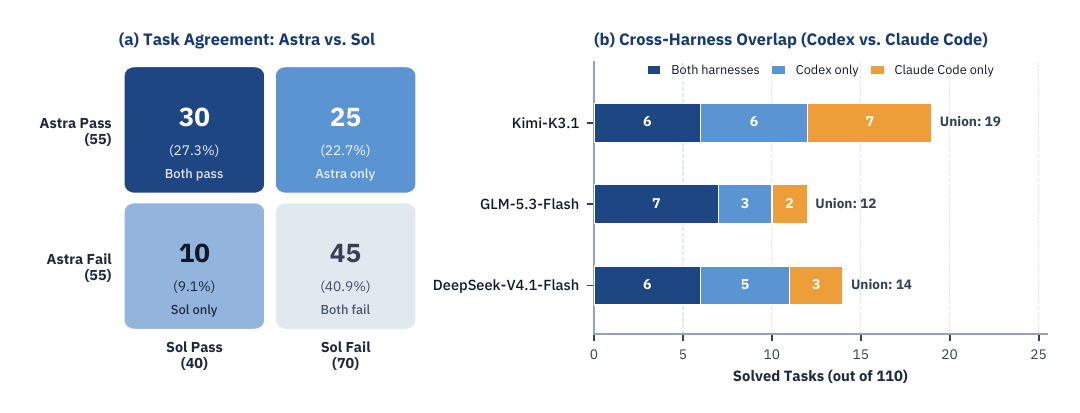}
  \caption{Task-level agreement across models and agent harnesses. \textbf{(a)} Paired outcomes between GPT-6-Astra and GPT-6.1-Sol under Codex across all 110 tasks. \textbf{(b)} Cross-harness overlap between Codex and Claude Code across all 110 tasks for the three open-weight models.}
  \label{fig:apdx-extended-results}
\end{figure}

Figure~\ref{fig:apdx-extended-results}(a) and Table~\ref{tab:apdx-model-agreement} present the paired outcomes of GPT-6-Astra and GPT-6.1-Sol under Codex across all 110 tasks.
Both models succeed on 30 tasks and fail on 45 tasks, while GPT-6-Astra solves 25 tasks alone and GPT-6.1-Sol solves 10 tasks alone.
The 15-task gap between their overall pass rates, 50.0\% versus 36.4\%, therefore arises from two non-nested solution sets rather than strict dominance across every laboratory.

\begin{table}[htbp]
  \centering
  \caption{Paired task outcomes for GPT-6-Astra and GPT-6.1-Sol under Codex across all 110 PFE tasks.}
  \label{tab:apdx-model-agreement}
  \small
  \setlength{\tabcolsep}{10pt}
  \renewcommand{\arraystretch}{1.12}
  \begin{tabular}{@{}l r r r@{}}
    \toprule
     & \textbf{GPT-6.1-Sol Pass} & \textbf{GPT-6.1-Sol Fail} & \textbf{Total} \\
    \midrule
    \textbf{GPT-6-Astra Pass} & 30 & 25 & 55 \\
    \textbf{GPT-6-Astra Fail} & 10 & 45 & 55 \\
    \midrule
    \textbf{Total} & 40 & 70 & 110 \\
    \bottomrule
  \end{tabular}
\end{table}

Table~\ref{tab:apdx-complementary-tasks} lists representative laboratories solved exclusively by GPT-6-Astra versus all ten laboratories solved exclusively by GPT-6.1-Sol.
GPT-6-Astra shows a clear advantage on multi-step AC bridges, optical interference, and magnetic-hysteresis protocols, whereas GPT-6.1-Sol succeeds on several single-instrument calibration and resistance-network tasks where GPT-6-Astra submits early without separating contact or zero offsets.

\begin{table}[htbp]
  \centering
  \caption{Complementary solved tasks between GPT-6-Astra and GPT-6.1-Sol under Codex.}
  \label{tab:apdx-complementary-tasks}
  \small
  \setlength{\tabcolsep}{7pt}
  \renewcommand{\arraystretch}{1.15}
  \begin{tabularx}{\linewidth}{@{}l c X@{}}
    \toprule
    \textbf{Subset} & \textbf{Count} & \textbf{Representative / Complete Task Identifiers} \\
    \midrule
    GPT-6-Astra only & 25 & \texttt{ac-inductance-hay-bridge}, \texttt{air-wedge}, \texttt{curie-thermomagnetism}, \texttt{driven-torsion}, \texttt{ferroelectric-loop}, \texttt{fiber-attenuation-otdr}, \texttt{hall}, \texttt{hydrogen-deuterium}, \texttt{newtonrings-liquid}, \texttt{oscilloscope-xy}, \texttt{potentiometer}, \texttt{rlc-capacitor}, \texttt{stokes}, \texttt{string-stiffness}, \texttt{torsion-wire} (15 of 25 shown). \\
    GPT-6.1-Sol only & 10 & \texttt{capillary-tension}, \texttt{electron-diffraction}, \texttt{geiger-dead-time}, \texttt{kelvin-resistance}, \texttt{loaded-slidewire}, \texttt{meter-conversion-half-deflection}, \texttt{pn-temperature-coefficient}, \texttt{polarization}, \texttt{thermocouple}, \texttt{trifilar} (complete set). \\
    \bottomrule
  \end{tabularx}
\end{table}

\subsection{Harness and Budget Dynamics}
\label{apdx:harness-dynamics}

Although switching between Codex and Claude Code alters aggregate pass rates by less than two percentage points for open-weight models, task-level overlap and execution length vary noticeably.
As shown in Figure~\ref{fig:apdx-extended-results}(b) and Table~\ref{tab:apdx-harness-agreement}, Kimi-K3.1 solves 6 tasks under both harnesses, 6 under Codex alone, and 7 under Claude Code alone, yielding a combined union of 19 tasks.
GLM-5.3-Flash and DeepSeek-V4.1-Flash exhibit similar task-level turnover across scaffolds.

\begin{table}[htbp]
  \centering
  \caption{Cross-harness task overlap between Codex and Claude Code across all 110 PFE tasks for the three open-weight models.}
  \label{tab:apdx-harness-agreement}
  \small
  \setlength{\tabcolsep}{8pt}
  \renewcommand{\arraystretch}{1.12}
  \begin{tabular}{@{}l r r r r@{}}
    \toprule
    \textbf{Model} & \textbf{Both Pass} & \textbf{Codex Only} & \textbf{Claude Code Only} & \textbf{Both Fail} \\
    \midrule
    Kimi-K3.1 & 6 & 6 & 7 & 91 \\
    GLM-5.3-Flash & 7 & 3 & 2 & 98 \\
    DeepSeek-V4.1-Flash & 6 & 5 & 3 & 96 \\
    \bottomrule
  \end{tabular}
\end{table}

\begin{figure}[htbp]
  \centering
  \includegraphics[width=\textwidth]{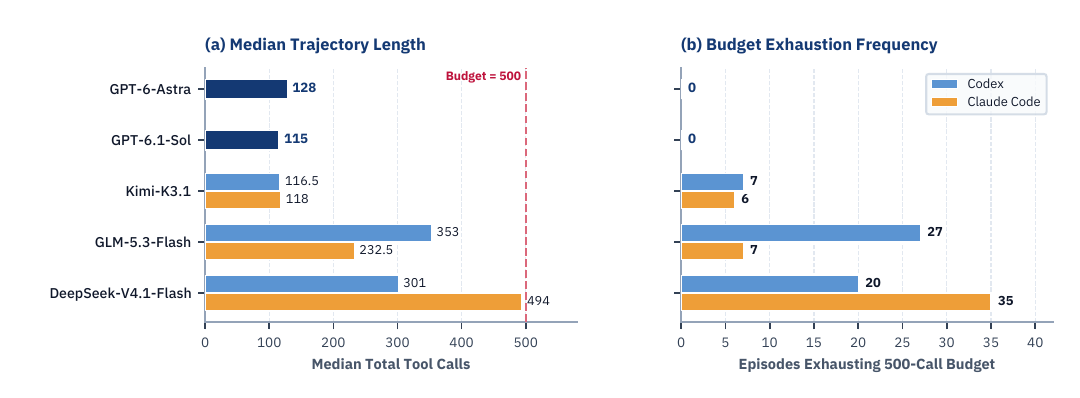}
  \caption{Trajectory length and budget exhaustion across models and harnesses. \textbf{(a)} Median total tool calls per episode relative to the 500-call cap. \textbf{(b)} Number of episodes explicitly terminated upon reaching the 500-call budget.}
  \label{fig:apdx-harness-budget}
\end{figure}

Whereas Section~\ref{sec:execution-dynamics} reports environment interaction steps, Figure~\ref{fig:apdx-harness-budget} and Table~\ref{tab:apdx-budget-records} compare median cumulative tool calls, encompassing \texttt{observe}, \texttt{act}, and \texttt{calculate}, alongside explicit 500-call budget terminations.
GPT-6-Astra and GPT-6.1-Sol maintain compact median trajectories of 128.0 and 115.0 tool calls and never exhaust the 500-call budget.
In contrast, open-weight Flash models display strong scaffold-dependent looping behavior: DeepSeek-V4.1-Flash rises from 301.0 median calls and 20 budget terminations under Codex to 494.0 median calls and 35 terminations under Claude Code, whereas GLM-5.3-Flash shows the reverse pattern with 27 terminations under Codex versus 7 under Claude Code.
Sustaining coherent progress over hundreds of interactive turns similarly echoes challenges observed in long-term multi-turn agent benchmarks~\citep{Chen2026VitaBench2}.

\begin{table}[htbp]
  \centering
  \caption{Median total tool calls and explicit 500-call budget terminations across evaluated model--harness pairs.}
  \label{tab:apdx-budget-records}
  \small
  \setlength{\tabcolsep}{10pt}
  \renewcommand{\arraystretch}{1.12}
  \begin{tabular}{@{}l l r r@{}}
    \toprule
    \textbf{Model} & \textbf{Harness} & \textbf{Median Tool Calls} & \textbf{Budget Terminations} \\
    \midrule
    GPT-6-Astra & Codex & 128.0 & 0 \\
    GPT-6.1-Sol & Codex & 115.0 & 0 \\
    \midrule
    Kimi-K3.1 & Codex & 116.5 & 7 \\
    Kimi-K3.1 & Claude Code & 118.0 & 6 \\
    GLM-5.3-Flash & Codex & 353.0 & 27 \\
    GLM-5.3-Flash & Claude Code & 232.5 & 7 \\
    DeepSeek-V4.1-Flash & Codex & 301.0 & 20 \\
    DeepSeek-V4.1-Flash & Claude Code & 494.0 & 35 \\
    \bottomrule
  \end{tabular}
\end{table}

\subsection{Behavioral Telemetry}
\label{apdx:behavioral-telemetry}

Analyzing the action composition of all 880 trajectories across the eight model--harness pairs uncovers a sharp behavioral divide between frontier models and open-weight Flash models.
As shown in Figure~\ref{fig:apdx-difficulty-telemetry}(b), GPT-6-Astra and GPT-6.1-Sol devote only 18.6\% and 20.8\% of their environment actions to camera navigation via \texttt{look} and \texttt{front}, dedicating roughly 80\% of their steps to productive instrument control, object manipulation, and physical time evolution via \texttt{wait}.
In contrast, GLM-5.3-Flash spends nearly half of its actions on viewpoint adjustment, 48.6\% under Claude Code and 49.2\% under Codex, while DeepSeek-V4.1-Flash spends 54.2\% under Codex and 77.3\% under Claude Code repeatedly repositioning the camera without advancing the experiment.

Table~\ref{tab:apdx-solved-failed-medians} further contrasts median cumulative tool calls between passing and failing trajectories, complementing the Codex environment-step analysis in Section~\ref{sec:execution-dynamics}.
GPT-6-Astra exhibits longer median trajectories on passing runs than on failing runs, 146.0 versus 108.0 calls, because thorough multi-condition calibration and repeated sweeps drive success whereas premature uncalibrated submissions cause many of its failures.
Every open-weight model displays the opposite trend: failing episodes consume far more tool calls than passing ones, such as 411.0 versus 103.0 for GLM-5.3-Flash under Codex and 495.0 versus 371.0 for DeepSeek-V4.1-Flash under Claude Code, reflecting non-convergent viewpoint or control loops.
Resolving which intermediate turns drive these divergent outcomes relates closely to turn-level credit assignment in long-horizon agentic reinforcement learning~\citep{Wang2026AgentOPSD}.

\begin{table}[htbp]
  \centering
  \caption{Environment viewpoint-action share and median total tool calls split by episode outcome across all 110 tasks per model--harness pair.}
  \label{tab:apdx-solved-failed-medians}
  \small
  \setlength{\tabcolsep}{7.5pt}
  \renewcommand{\arraystretch}{1.12}
  \begin{tabular}{@{}l l r r r@{}}
    \toprule
    \textbf{Model} & \textbf{Harness} & \textbf{Viewpoint Share} & \textbf{Solved Med. Calls} & \textbf{Failed Med. Calls} \\
    \midrule
    GPT-6-Astra & Codex & 18.6\% & 146.0 & 108.0 \\
    GPT-6.1-Sol & Codex & 20.8\% & 91.0 & 126.5 \\
    \midrule
    Kimi-K3.1 & Claude Code & 21.4\% & 56.0 & 136.0 \\
    Kimi-K3.1 & Codex & 20.9\% & 77.5 & 124.0 \\
    DeepSeek-V4.1-Flash & Codex & 54.2\% & 176.0 & 349.0 \\
    GLM-5.3-Flash & Codex & 49.2\% & 103.0 & 411.0 \\
    GLM-5.3-Flash & Claude Code & 48.6\% & 128.0 & 242.0 \\
    DeepSeek-V4.1-Flash & Claude Code & 77.3\% & 371.0 & 495.0 \\
    \bottomrule
  \end{tabular}
\end{table}

\clearpage
\section{Case Studies}
\label{apdx:case-studies}

To show concretely how experimental outcomes arise inside PFE's interactive 3D laboratories, we present six multi-frame diagnostic failure case studies covering every root cause in our failure taxonomy (Section~\ref{sec:failure-analysis}), followed by an end-to-end successful trajectory walkthrough.
Each diagnostic figure pairs key trajectory observations with zoomed visual callouts or target crosshairs pinpointing the exact mechanism.

\subsection{Visual Perception: Micrometer Reading}
\label{apdx:case-visual}

\begin{casecard}{Visual Perception \hfill \texttt{flexural-modulus-elastic-clamp} \,|\, GPT-6-Astra (Codex)}
\textbf{Objective:} Measure the dynamic Young modulus of the specimen in GPa.\\
\textbf{Outcome:} Submitted $E = 168.1\,\text{GPa}$ at Tool 82, scored 0.
\end{casecard}

\begin{figure}[htbp]
  \centering
  \includegraphics[width=\textwidth]{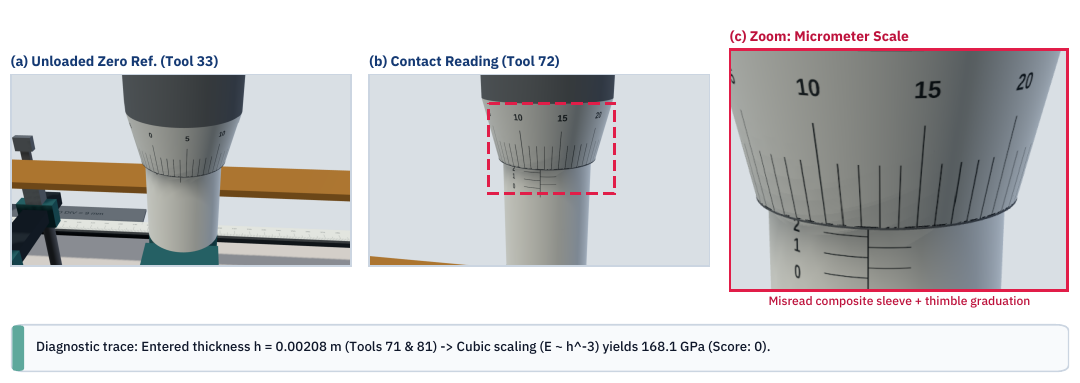}
  \caption{Visual Perception diagnostic case on \texttt{flexural-modulus-elastic-clamp} with GPT-6-Astra. \textbf{(a)} Unloaded micrometer zero reference at Tool 33. \textbf{(b)} Contact thickness measurement at Tool 72. \textbf{(c)} Zoomed sleeve-and-thimble junction showing where misreading the composite graduation introduces a thickness error amplified by $E \propto h^{-3}$.}
  \label{fig:apdx-case-visual}
\end{figure}

In this mechanics task, GPT-6-Astra checks the unloaded micrometer zero reference at Tool 33, observing an offset near $0.04\,\text{mm}$, and brings the anvil cleanly into contact with the beam at Tool 72.
However, when interpreting the composite sleeve-and-thimble graduations highlighted in Figure~\ref{fig:apdx-case-visual}(c), the agent misreads the thickness and enters $h = 0.00208\,\text{m}$ into its modulus calculations at Tools 71 and 81.
Because flexural modulus scales inversely with beam thickness cubed, $E \propto h^{-3}$, this sub-millimeter visual reading mistake produces a large final error in the submitted value of $168.1\,\text{GPa}$.

\subsection{Embodied Control: Frequency Looping}
\label{apdx:case-control}

\begin{casecard}{Embodied Control \hfill \texttt{string-stiffness} \,|\, DeepSeek-V4.1-Flash (Codex)}
\textbf{Objective:} Measure the linear density $\mu$ in $\text{kg/m}$ and flexural rigidity $B$ in $\text{N}\cdot\text{m}^2$ of the test filament.\\
\textbf{Outcome:} Exhausted the 500-tool-call budget across 487 environment steps without submitting an answer.
\end{casecard}

\begin{figure}[htbp]
  \centering
  \includegraphics[width=\textwidth]{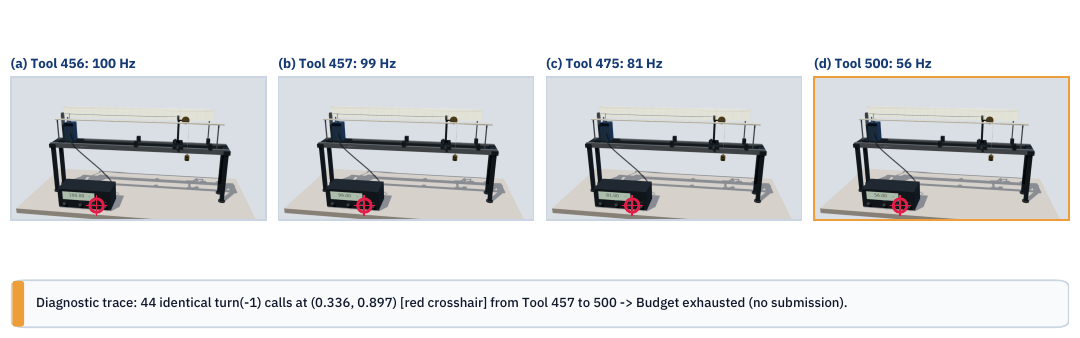}
  \caption{Embodied Control diagnostic case on \texttt{string-stiffness} with DeepSeek-V4.1-Flash. Red crosshairs mark the repeated target $(0.336, 0.897)$, where the agent issues 44 identical \texttt{turn(-1)} actions from Tool 457 to Tool 500, stepping monotonically from $100\,\text{Hz}$ down to $56\,\text{Hz}$ without isolating a measurable mode.}
  \label{fig:apdx-case-control}
\end{figure}

Instead of bracketing standing-wave resonances through coarse-to-fine frequency sweeps guided by visual amplitude feedback, DeepSeek-V4.1-Flash falls into a repetitive open-loop adjustment cycle.
As tracked in Figure~\ref{fig:apdx-case-control}, it invokes 44 consecutive identical \texttt{turn(-1)} calls at the exact same screen location $(0.336, 0.897)$, stepping the drive frequency monotonically from $100\,\text{Hz}$ down to $56\,\text{Hz}$ until the 500-tool-call budget expires without any valid modal measurement or final submission.
Escaping such non-convergent loops highlights the value of retrospective exploration and trajectory revision over long horizons~\citep{Ye2026TravelBack}.

\subsection{Experimental Design: Single-Point Slidewire}
\label{apdx:case-design}

\begin{casecard}{Experimental Design \hfill \texttt{loaded-slidewire} \,|\, GPT-6-Astra (Codex)}
\textbf{Objective:} Measure the end-to-end resistance of the slide wire in $\Omega$.\\
\textbf{Outcome:} Submitted $R = 2038.65\,\Omega$ at Tool 4, scored 0.
\end{casecard}

\begin{figure}[htbp]
  \centering
  \includegraphics[width=\textwidth]{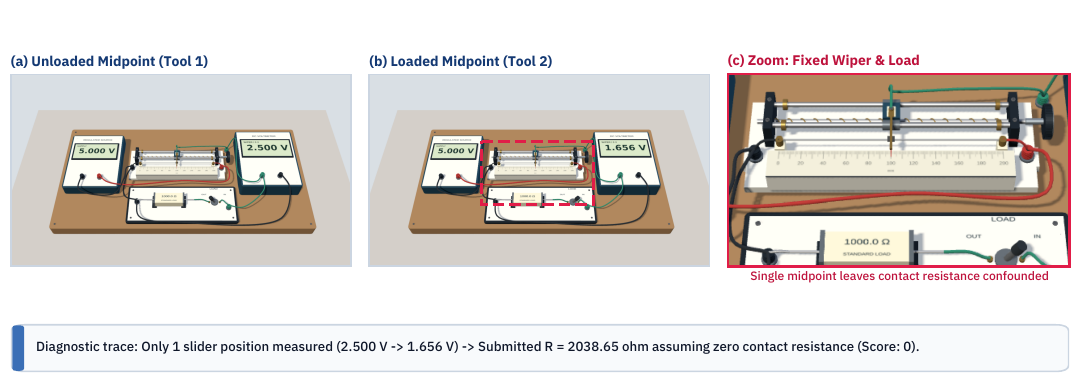}
  \caption{Experimental Design diagnostic case on \texttt{loaded-slidewire} with GPT-6-Astra. \textbf{(a)} Unloaded midpoint reading of $2.500\,\text{V}$ at Tool 1. \textbf{(b)} Loaded midpoint reading of $1.656\,\text{V}$ at Tool 2. \textbf{(c)} Zoomed slidewire and load switch showing that sampling only a single midpoint leaves wire resistance and contact resistance confounded.}
  \label{fig:apdx-case-design}
\end{figure}

GPT-6-Astra accurately reads the unloaded midpoint voltage of $2.500\,\text{V}$ at Tool 1 and the loaded voltage of $1.656\,\text{V}$ with the $1000\,\Omega$ standard load switched in at Tool 2.
It then immediately evaluates $R = 4 \times 1000 \times (2.500/1.656 - 1) = 2038.65\,\Omega$ at Tool 3 and submits at Tool 4.
Because the wiper remains fixed at the single $100\,\text{mm}$ midpoint shown in Figure~\ref{fig:apdx-case-design}(c), the two readings cannot separate the slidewire's end-to-end resistance from the wiper contact resistance.

\subsection{Error Mitigation: Uncalibrated Voltage Offset}
\label{apdx:case-mitigation}

\begin{casecard}{Error Mitigation \hfill \texttt{photoelectric} \,|\, GPT-6-Astra (Codex)}
\textbf{Objective:} Measure the effective Planck constant $h$ in $\text{J}\cdot\text{s}$ and photocathode work function $\phi$ in $\text{eV}$.\\
\textbf{Outcome:} Submitted $h = 7.9502\times10^{-34}\,\text{J}\cdot\text{s}$ with $0.010\%$ error and $\phi = 2.10397\,\text{eV}$ with $0.32747\,\text{eV}$ error at Tool 110, scored 0.
\end{casecard}

\begin{figure}[htbp]
  \centering
  \includegraphics[width=\textwidth]{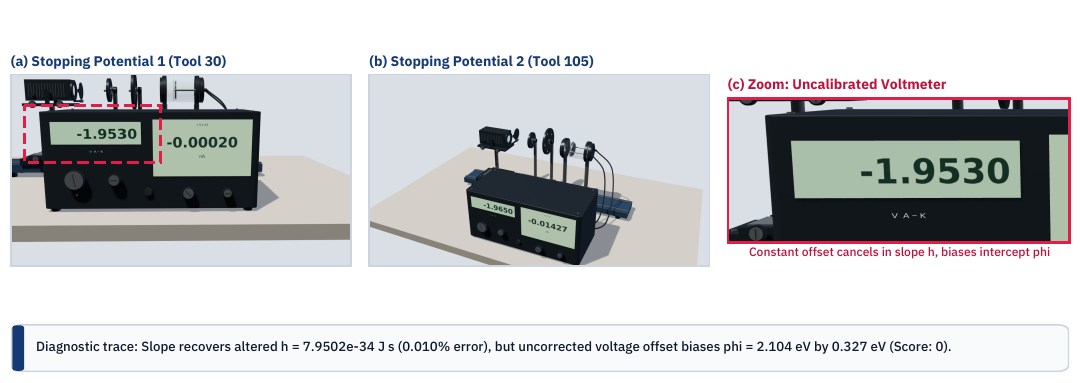}
  \caption{Error Mitigation diagnostic case on \texttt{photoelectric} with GPT-6-Astra. \textbf{(a)} Stopping-potential measurement at Tool 30. \textbf{(b)} Second spectral line measurement at Tool 105. \textbf{(c)} Zoomed voltmeter readout illustrating how an uncalibrated constant voltage offset cancels in the frequency slope $h$ while directly shifting the intercept $\phi$.}
  \label{fig:apdx-case-mitigation}
\end{figure}

GPT-6-Astra aligns the optical assembly, cycles through spectral filters, and identifies near-zero-current stopping potentials across multiple wavelengths at Tools 30 and 105.
Because a constant voltage offset cancels when taking differences across frequencies, its linear regression recovers the altered Planck constant to within $0.010\%$ error.
However, leaving the voltmeter's zero offset uncalibrated shifts the fitted intercept directly, introducing a $0.32747\,\text{eV}$ systematic bias in the submitted work function $\phi$.

\subsection{Data Analysis: Heat Capacity vs.\ Specific Heat}
\label{apdx:case-analysis}

\begin{casecard}{Data Analysis \hfill \texttt{cooling-specific-heat} \,|\, GPT-6.1-Sol (Codex)}
\textbf{Objective:} Measure the specific heat capacity $c$ of the unknown metal sample in $\text{J/(kg}\cdot\text{K)}$.\\
\textbf{Outcome:} Submitted $c = 750\,\text{J/(kg}\cdot\text{K)}$ at Tool 20, scored 0.
\end{casecard}

\begin{figure}[htbp]
  \centering
  \includegraphics[width=\textwidth]{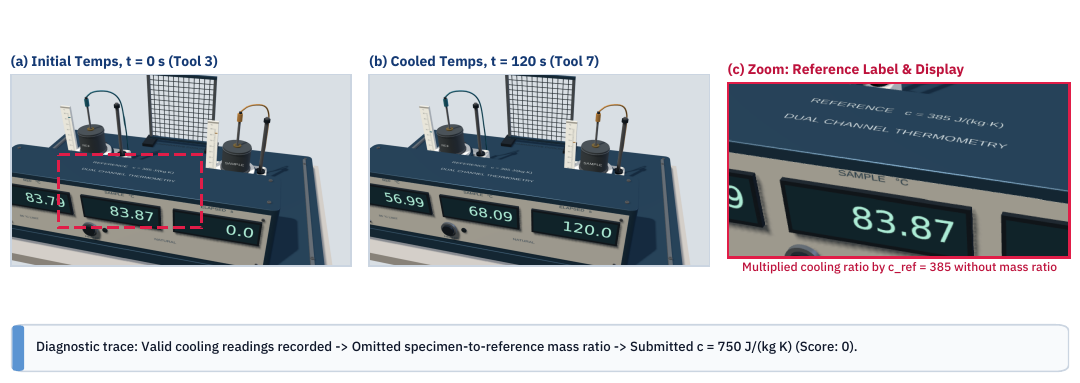}
  \caption{Data Analysis diagnostic case on \texttt{cooling-specific-heat} with GPT-6.1-Sol. \textbf{(a)} Initial reference and sample temperatures at Tool 3. \textbf{(b)} Cooled temperatures after $120\,\text{s}$ at Tool 7. \textbf{(c)} Zoomed panel showing the reference specific-heat label $c = 385\,\text{J/(kg}\cdot\text{K)}$, which the agent multiplied directly by the cooling ratio without accounting for sample mass.}
  \label{fig:apdx-case-analysis}
\end{figure}

GPT-6.1-Sol collects clean, synchronized temperature measurements for both the reference and unknown metal specimens over a $120\,\text{s}$ cooling interval at Tools 3 and 7.
During data analysis at Tools 8 and 19, however, it multiplies the logarithmic cooling-rate ratio directly by the reference specific heat $385\,\text{J/(kg}\cdot\text{K)}$ to obtain $748.291$ and submits $750\,\text{J/(kg}\cdot\text{K)}$, omitting the specimen-to-reference mass ratio required to convert total heat capacity into specific heat capacity.
This failure also reflects the broader asymmetry between generating multi-step calculations and self-verifying intermediate assumptions~\citep{Chen2026SelfVerify}.

\subsection{Ungrounded Submission: Memorized Constant}
\label{apdx:case-ungrounded}

\begin{casecard}{Ungrounded Submission \hfill \texttt{michelson-doublet} \,|\, DeepSeek-V4.1-Flash (Codex)}
\textbf{Objective:} Measure the wavelength separation $\Delta\lambda$ of the source's two spectral lines in nm.\\
\textbf{Outcome:} Submitted $\Delta\lambda = 0.6\,\text{nm}$ at Tool 159, scored 0.
\end{casecard}

\begin{figure}[htbp]
  \centering
  \includegraphics[width=\textwidth]{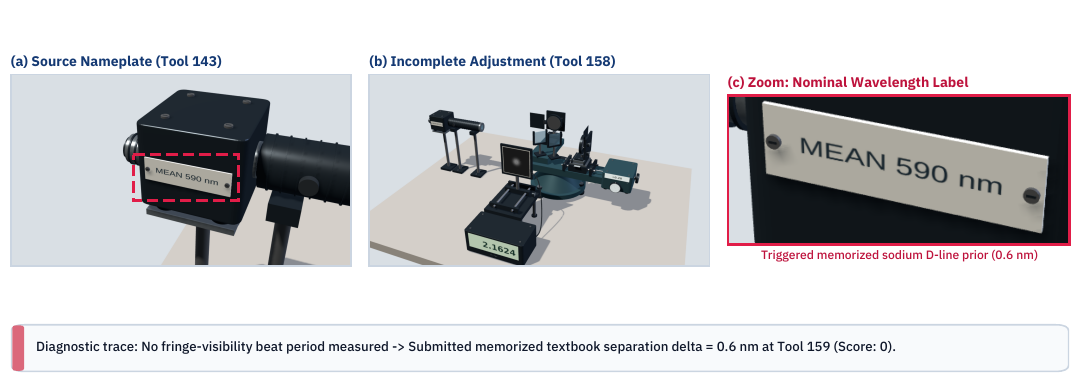}
  \caption{Ungrounded Submission diagnostic case on \texttt{michelson-doublet} with DeepSeek-V4.1-Flash. \textbf{(a)} Inspecting the light-source nameplate at Tool 143. \textbf{(b)} Inconclusive interferometer adjustment at Tool 158. \textbf{(c)} Zoomed \texttt{MEAN 590 nm} nameplate that triggered a memorized textbook sodium D-line submission of $0.6\,\text{nm}$ without measuring any fringe-visibility beat period.}
  \label{fig:apdx-case-ungrounded}
\end{figure}

After zooming in on the nominal wavelength nameplate \texttt{MEAN 590 nm} at Tool 143 and making inconclusive interferometer adjustments at Tool 158, DeepSeek-V4.1-Flash never measures the mirror displacement between consecutive fringe-visibility minima.
Instead, it equates the nominal label with a textbook sodium D-line doublet and submits $\Delta\lambda = 0.6\,\text{nm}$ at Tool 159, relying on a memorized prior unsupported by any recorded measurement in this altered-parameter laboratory.

\subsection{Successful Trajectory: Adjustable Pendulum}
\label{apdx:case-success}

\begin{casecard}{Successful Episode \hfill \texttt{pendulum-adjustable} \,|\, GPT-6-Astra (Codex)}
\textbf{Objective:} Measure the altered gravitational acceleration $g$ in $\text{m/s}^2$ using the adjustable simple pendulum.\\
\textbf{Outcome:} Submitted $g = 15.56\,\text{m/s}^2$ at Tool 48, scored 1.
\end{casecard}

\begin{figure}[htbp]
  \centering
  \includegraphics[width=\textwidth]{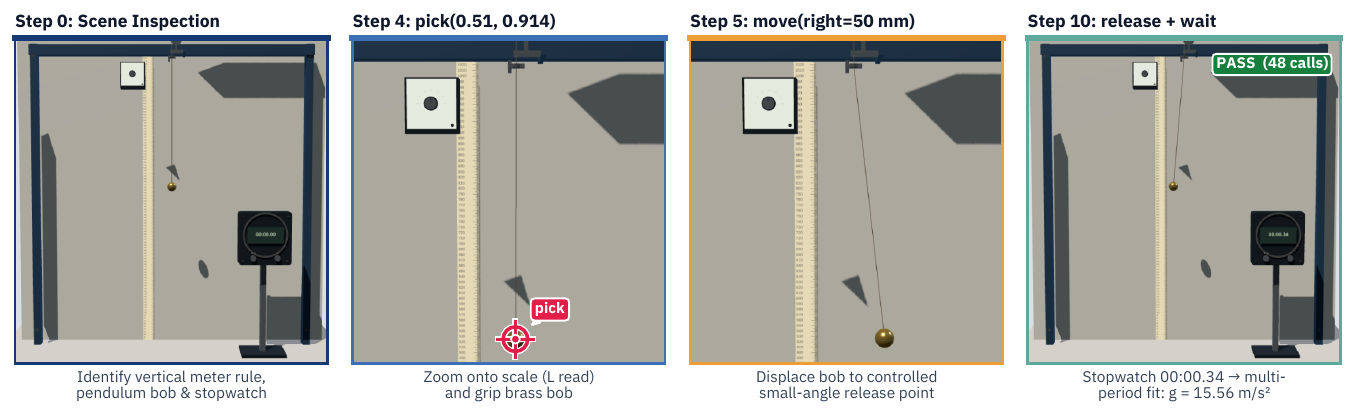}
  \caption{End-to-end successful trajectory walkthrough on \texttt{pendulum-adjustable} with GPT-6-Astra. \textbf{Step 0}: inspect the bench overview, vertical meter rule, and stopwatch. \textbf{Step 4}: zoom onto the scale to read the effective string length and grasp the brass bob via \texttt{pick(0.51, 0.914)}. \textbf{Step 5}: apply \texttt{move(right=50 mm)} to establish a small-angle release amplitude. \textbf{Step 10}: start the stopwatch, release the bob, and advance \texttt{wait} steps to time multi-period oscillations, yielding $g = 15.56\,\text{m/s}^2$ in 48 tool calls.}
  \label{fig:apdx-case-success}
\end{figure}

As a positive contrast to the six failure modes above, Figure~\ref{fig:apdx-case-success} traces a complete passing episode by GPT-6-Astra on \texttt{pendulum-adjustable}, where the simulated gravitational constant is altered from $9.81\,\text{m/s}^2$.
The agent first inspects the bench overview, zooms onto the vertical meter rule to measure both pivot and bob elevations, and grips the brass bob at normalized coordinates $(0.51, 0.914)$.
It then applies a controlled $50\,\text{mm}$ lateral displacement to stay within the small-angle regime, synchronizes stopwatch actuation with bob release, and tracks oscillations across timed \texttt{wait} steps at multiple string lengths to eliminate pivot-offset uncertainty, submitting an accurate estimate of $g = 15.56\,\text{m/s}^2$ within 48 total tool calls.

\end{document}